\documentclass{article}
\usepackage{ijcai27}

\usepackage{times}
\usepackage{url}
\usepackage[hidelinks]{hyperref}
\usepackage[utf8]{inputenc}
\usepackage[small]{caption}
\usepackage{graphicx}
\usepackage{amsmath}
\usepackage{amsthm}
\usepackage{amssymb}
\usepackage{xcolor}
\usepackage{booktabs}
\usepackage{float}
\usepackage{algorithm}
\usepackage{algorithmic}

\hypersetup{
  pdftitle={Train on the Detour: Forward-Efficient Data Selection from Label-Anchored Flows},
  pdfauthor={Jingwen Zhang, Lixin Zhan, Ke Qi, Xiaonan Lu, Zheng Wang, Yaping Wang, Kaixuan Zhang}
}

\newcommand{\lagdGr}{\mathrm{Gr}}
\newcommand{\lagdSt}{\mathrm{St}}
\newcommand{\lagdTopSub}{\mathrm{TopSub}}
\newcommand{\lagdCenter}{\mathrm{Center}}
\newcommand{\lagdLog}{\mathrm{Log}}
\newcommand{\lagdExp}{\mathrm{Exp}}
\newcommand{\lagdPT}{\mathrm{PT}}
\newcommand{\lagdEnd}{E_{\rm end}}
\newcommand{\lagdBend}{E_{\rm bend}}
\newcommand{\lagdInner}[2]{\left\langle #1,#2\right\rangle_{\Delta s}}

\title{Train on the Detour: Forward-Efficient\\Data Selection from Label-Anchored Flows}
\author{
  Jingwen Zhang$^{1,2*}$\quad
  Lixin Zhan$^{2,3*}$\quad
  Ke Qi$^{2,4}$\quad
  Xiaonan Lu$^{2}$\\[2pt]
  Zheng Wang$^{2}$\quad
  Yaping Wang$^{1\dagger}$\quad
  Kaixuan Zhang$^{2\dagger}$
  \affiliations
  \normalsize\setlength{\baselineskip}{12pt}\vspace{2pt}
  $^{1}$KLATASDS-MOE, School of Statistics, East China Normal University\\
  $^{2}$Corporate Research, Bosch (China) Investment Co., Ltd.\\
  $^{3}$School of Software and Microelectronics, Peking University\\
  $^{4}$Department of Pharmacology and Pharmacy, The University of Hong Kong
}

\begin{document}
\maketitle
\thispagestyle{plain}
\begingroup
\renewcommand{\thefootnote}{\fnsymbol{footnote}}
\footnotetext[1]{Equal contribution.}
\footnotetext[2]{\raggedright Corresponding authors\\
  \hspace*{1.8em}Yaping Wang (\href{mailto:ypwang@fem.ecnu.edu.cn}{ypwang@fem.ecnu.edu.cn})\\
  \hspace*{1.8em}Kaixuan Zhang (\href{mailto:kaixuan.zhang@cn.bosch.com}{kaixuan.zhang@cn.bosch.com})}
\endgroup

\begin{abstract}

In online data selection, estimating training utility from per-example gradients requires costly backward passes through large language models. We therefore examine representations already available from the forward pass. Examples with similar prediction losses can exhibit markedly different representation trajectories across layers. We investigate whether these trajectories can help determine which examples to train on next.
We propose Label-Anchored Geodesic Discrepancy (LAGD), a forward-efficient framework for online data selection. To construct a reference, LAGD projects each layer's token states onto a low-rank Grassmannian subspace and defines a label-anchored target subspace; the geodesic from the initial state to this target yields a minimum-energy reference trajectory. For scoring, we compare the observed layer-wise trajectory against this reference, detrend the endpoint-induced shift, and decompose the discrepancy into endpoint mismatch and low-frequency interior deviation. We sum the two standardized components to obtain the selection score without computing model-parameter gradients. Our experimental results demonstrate that training on only the top $10\%$ of data selected by LAGD can outperform full-data training while requiring substantially less selection time than gradient-based baselines. These results suggest that label-anchored trajectory discrepancies can serve as a useful signal for efficient data selection in instruction tuning.

\end{abstract}

\section{Introduction}

\begin{figure*}[t]
\centering
\includegraphics[width=0.75\textwidth]{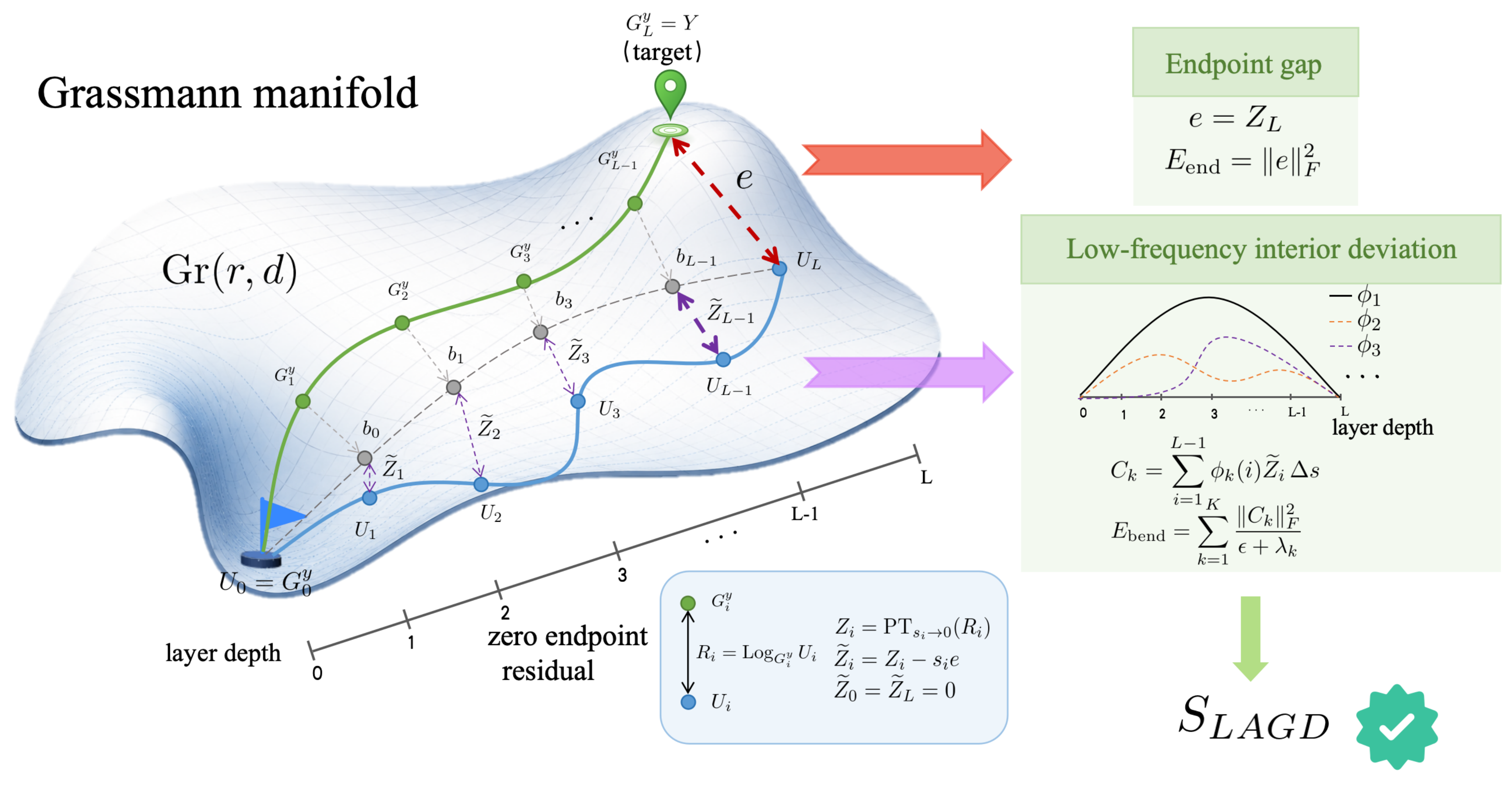}
\caption{Geometric overview of LAGD, read from left to right. Blue
points trace the observed response-subspace trajectory $[\mathbf U_i]$, while
green points follow the label-anchored shortest Grassmann geodesic
$G_i^Y$. Transporting their deviations to a common tangent space gives
$\mathbf Z_i$: the terminal residual defines $E_{\rm end}$, and the
low-frequency Dirichlet energy of the detrended interior residual
defines $E_{\rm bend}$. Their calibrated sum is the final LAGD score
used to rank candidate examples.}
\label{fig:lagd-overview}
\end{figure*}

Supervised fine-tuning (SFT) enables large language models (LLMs) to
adapt to downstream tasks with substantially fewer examples than
pretraining, yet instruction pools often exceed the available training
budget. Data selection therefore aims to identify examples with high
expected training utility. Existing approaches commonly estimate training utility through per-example gradients, gradient matching, or influence on a target objective~\cite{koh2017influence,paul2021data,killamsetty2021gradmatch,xia2024less}. However, many of these criteria require a separate backward pass for each candidate example to obtain its parameter gradient. For modern LLMs, repeatedly backpropagating through the full model creates substantial computational and memory overhead. Moreover, parameter-space signals primarily characterize the local update induced by an example, providing limited information about how the model's internal representations evolve during prediction.

A forward-only alternative can reuse information produced during a forward pass. Existing forward-based criteria typically rely on terminal quantities, such as loss, confidence, entropy, or final-layer representations~\cite{chen2023alpagasus,liu2024deita,liu2024selectit,li2024superfiltering}. Although efficient to obtain, these quantities capture only the endpoint of computation. Since LLM predictions are formed through successive transformations across layers, similar terminal signals can conceal substantially different representation trajectories. A response may gradually align with the gold target, or remain misaligned until later layers compensate for earlier deviations. This motivates evaluating both the final representation and the layerwise process through which it is formed.

We propose to view the layerwise hidden states of a model as a
representation flow. Such a flow is naturally available from a forward
pass and captures the evolution of response representations across model
depth. However, directly comparing hidden-state vectors introduces
several challenges. Response sequences contain different numbers of
prediction tokens, making their hidden-state matrices inconsistent in
size. In addition, high-dimensional hidden spaces contain redundant and
weak variation directions, while individual vector bases do not provide
an intrinsic description of representation structure. To address these
issues, we represent each layer's response states by a low-rank
principal subspace and model the resulting trajectory on the Grassmann
manifold. This representation preserves the dominant structural
variation of response states, suppresses weak components, and removes
basis ambiguity because a subspace is invariant to rotations of its
orthonormal basis.

A representation flow alone describes how a model processes an example,
but it does not specify whether this evolution follows a desirable
direction. We therefore construct a supervised reference from the gold
response. The output-head cross-entropy gradient provides a lightweight
label-directed correction in the final hidden representation space,
whose induced principal subspace defines a target state on the same
Grassmann manifold. Since intermediate supervision is unavailable, we
connect the initial representation state and the target using the
shortest Grassmann geodesic as a canonical reference between the two
endpoints. Based on this construction, we introduce \emph{Label-Anchored Geodesic Discrepancy} (LAGD), a forward-only data selection framework that compares the observed response-subspace trajectory with a gold-directed geodesic reference. The resulting layerwise discrepancy is decomposed into the final mismatch to the target and an interior residual with zero endpoints, obtained after removing the trajectory trend induced by that mismatch. These two components measure the unresolved endpoint correction and the coherent deviation accumulated during representation formation.

\section{Related Work}
\label{sec:related_work}

\subsection{Instruction Data Selection}

\paragraph{Simple and output-level selection signals.} Early model-aware selectors prioritize examples with high loss or large gradient magnitude, treating difficulty or update size as a proxy for training value \cite{loshchilov2015online,paul2021data}. Because per-candidate gradients are expensive for LLMs, instruction-data selection often uses forward-accessible signals such as response length \cite{zhao2024long}, loss, confidence, or output probabilities. Recent methods make these signals richer: UDS combines terminal-logit statistics with diversity \cite{zou2025uds}, while Importance-Aware Data Selection measures the response-loss change caused by a retrieved demonstration \cite{jiang2026importance}. These methods are efficient and practically useful, but surface and output statistics cannot distinguish different layerwise computations that reach similar terminal predictions. Representation trajectories therefore offer complementary information rather than merely another scalar proxy.

\paragraph{External evaluators and reference data.} A second line introduces additional supervision to make selection reflect data quality or downstream relevance. AlpaGasus and DEITA obtain quality or complexity judgments from evaluator LLMs, while SelectIT relies on repeated model-based judgments \cite{chen2023alpagasus,liu2024deita,liu2024selectit}. Superfiltering and T-SHIRT compute instruction-following scores with a scoring model that can be smaller than the learner \cite{li2024superfiltering,fu2025tshirt}; RICo instead measures candidate contributions on a separately constructed assessment set \cite{yang2026rico}. These references can improve task awareness, but a fixed assessor may not track the current learner's evolving weaknesses, and a target-specific reference must be reconstructed or rescored when the target distribution changes. LAGD uses the current model and each candidate's own gold response, avoiding both dependencies.

\paragraph{Gradient- and influence-based selection.} Gradient methods estimate training effects more directly. Influence functions approximate a sample's effect on a target objective, while gradient matching seeks subsets that reproduce a larger dataset's update \cite{koh2017influence,killamsetty2021gradmatch}. For instruction tuning, LESS aligns training and target gradients \cite{xia2024less}, GIST recovers a validation-gradient subspace \cite{min2026gist}, and GREATS estimates validation-loss reduction online \cite{wang2024greats}. These methods provide principled local update signals, but require backward propagation or gradient-feature construction and often an auxiliary target set. Their object is the induced parameter update; LAGD instead studies the forward representation process without per-example Transformer backward.

\subsection{Layerwise Representation Trajectories}

Layerwise representation analysis studies how hidden states evolve
across network depth. SVCCA and CKA compare representations using
correlation- and kernel-based similarities, while probing tracks
linguistic information across Transformer layers
\cite{raghu2017svcca,kornblith2019cka,tenney2019bert}. Grassmann geometry
provides basis-invariant tools for comparing low-rank subspaces
\cite{edelman1998geometry,bendokat2024grassmann}. These works primarily
characterize or compare representations rather than use an example's
full depth trajectory for data selection. LAGD addresses this gap by
evaluating candidate-specific response-subspace trajectories against a
label-anchored geometric reference.

\section{Problem Setup and Geometric Preliminaries}
\label{sec:setup}

\subsection{Data Selection}

Let $\mathcal D$ be a pool of supervised fine-tuning examples, and let
$\mathcal C\subseteq\mathcal D$ be the candidate set considered at one
selection step. Each example is a prompt--response pair $(x,y)$. We
write $\mathbf z=(z_0,\ldots,z_{T-1})$ for its tokenized prompt--response
sequence. We score the examples in $\mathcal C$ using the current autoregressive
model $f_{\boldsymbol{\theta}}$, which has $L$ Transformer blocks, hidden dimension
$d$, and output matrix $\mathbf W_{\mathrm{out}}$.

A selector assigns each example a candidate-set-relative score
$S_{\boldsymbol{\theta},\mathcal C}(x,y)$ and selects the top $B$ examples:
\[
\mathcal S
=
\mathop{\rm TopB}_{(x,y)\in\mathcal C}
S_{\boldsymbol{\theta},\mathcal C}(x,y),
\qquad
|\mathcal S|=B.
\]
In the online setting, selection proceeds over candidate groups
$\mathcal C_1,\mathcal C_2,\ldots$. At round $t$, the current model
$f_{\boldsymbol{\theta}_t}$ scores $\mathcal C_t$ and selects $\mathcal S_t$ using
the rule above. The model is then updated on $\mathcal S_t$, and the
resulting parameters $\boldsymbol{\theta}_{t+1}$ are used to score the next candidate
group $\mathcal C_{t+1}$.

\subsection{Grassmann Geometry}

The Stiefel manifold
\[
\mathrm{St}(d,r)
=
\{\mathbf U\in\mathbf R^{d\times r}:\mathbf U^\top\mathbf U=\mathbf I_r\}
\]
contains orthonormal bases of $r$-dimensional subspaces in $\mathbf R^d$. Since $\mathbf U$ and $\mathbf U\mathbf Q$ represent the same subspace for any $\mathbf Q\in O(r)$, the Grassmann manifold is defined as the quotient space
\[
\mathrm{Gr}(r,d)
=
\mathrm{St}(d,r)/O(r),
\]
where $[\mathbf U]$ denotes the equivalence class of $\mathbf U$.

For $[\mathbf U],[\mathbf V]\in\mathrm{Gr}(r,d)$, their principal angles satisfy
\[
\cos\vartheta_k
=
\sigma_k(\mathbf U^\top\mathbf V),
\qquad
k=1,\ldots,r,
\]
and the canonical geodesic distance is
\[
d_{\mathrm{Gr}}([\mathbf U],[\mathbf V])
=
\left(
\sum_{k=1}^{r}\vartheta_k^2
\right)^{1/2}.
\]
We use $\mathrm{Log}_{[\mathbf U]}([\mathbf V])$, $\mathrm{Exp}_{[\mathbf U]}(\boldsymbol{\xi})$, and
$\mathrm{PT}^{\gamma}_{[\mathbf U]\rightarrow[\mathbf V]}$ to denote the Riemannian
logarithm, exponential map, and parallel transport along a specified
path $\gamma$, respectively.

\section{Method}
\label{sec:method}

\subsection{Overview}

LAGD compares the layerwise response trajectory observed in a
forward pass with a label-anchored geometric reference.
The gold tokens define an endpoint, and the shortest Grassmann
geodesic from the initial subspace to this endpoint gives a reference at each layer. We split their discrepancy
into endpoint mismatch and low-frequency interior deviation, which
capture, respectively, the terminal label-relative gap and coherent path
structure missed by the endpoint. Their standardized sum ranks
candidates, without requiring model-parameter gradients.
Algorithm~\ref{alg:lagd} makes the complete scoring procedure explicit.

\subsection{From Response States to an Observed Trajectory}
\label{sec:response_trajectory}

We run a forward pass on the prompt $x$ and its gold response $y$. At each sampled depth $i$, we collect the hidden states $\mathbf h_{i,p_j}$ at the $m$ positions $p_j$ used to predict the response tokens $z_{p_j+1}$. We summarize their response-level structure by
\[
\mathbf H_i
=
{\rm Center}
\left([\mathbf h_{i,p_1},\ldots,\mathbf h_{i,p_m}]^\top\right).
\]
Here ${\rm Center}$ subtracts the mean response state from every row, and
${\rm TopSub}_r(\mathbf H_i)$ denotes the top-$r$ right-singular subspace, using
one shared rank $r\leq m-1$; the underlying truncated SVD gives the
optimal rank-$r$ approximation in Frobenius norm
\cite{eckart1936approximation}. Thus
$[\mathbf U_i]={\rm TopSub}_r(\mathbf H_i)$ lies in
${\rm Gr}(r,d)$. This fixed-rank representation makes responses of
different lengths comparable without depending on a particular
subspace basis. Across layers, these points form the observed trajectory
$\Gamma_{x,y}=([\mathbf U_0],\ldots,[\mathbf U_L])$ in ${\rm Gr}(r,d)$. It records how
the response structure evolves across depth, but does not yet say how
that evolution relates to the gold response.

\subsection{From the Gold Response to a Reference Trajectory}
\label{sec:label_target_main}
\label{sec:label_geodesic}

\begin{table*}[!t]
\centering
{\footnotesize
\setlength{\tabcolsep}{2.5pt}
\newcommand{\lagdmeanstd}[2]{\mbox{{\small $#1$}\raisebox{0.15ex}{\,$\pm #2$}}}
\newcommand{\lagdbestmeanstd}[2]{\mbox{{\small $\mathbf{#1}$}\raisebox{0.15ex}{\,$\pm #2$}}}
\begin{tabular*}{\textwidth}{@{\extracolsep{\fill}}lccccccc@{}}
\toprule
Benchmark & Full & Random & Max-Grad & GREATS & UDS & T-SHIRT & LAGD variant \\
\midrule
\multicolumn{8}{l}{\textit{Qwen3-8B}} \\
ARC-C & \lagdmeanstd{62.37}{0.70} & \lagdmeanstd{61.95}{0.09} & \lagdbestmeanstd{64.08}{0.09} & \lagdmeanstd{62.94}{0.34} & \lagdmeanstd{62.14}{0.21} & \lagdmeanstd{61.89}{0.38} & \lagdmeanstd{62.96}{0.24} \\
GSM8K & \lagdmeanstd{83.30}{2.15} & \lagdmeanstd{86.25}{1.36} & \lagdmeanstd{85.97}{1.52} & \lagdmeanstd{86.18}{1.20} & \lagdmeanstd{86.78}{0.58} & \lagdmeanstd{86.50}{0.70} & \lagdbestmeanstd{86.96}{0.61} \\
IFEval & \lagdmeanstd{30.56}{1.40} & \lagdmeanstd{35.00}{1.51} & \lagdmeanstd{41.77}{0.25} & \lagdmeanstd{40.91}{1.85} & \lagdmeanstd{39.86}{0.70} & \lagdmeanstd{40.11}{0.55} & \lagdbestmeanstd{42.76}{0.65} \\
\midrule
\multicolumn{8}{l}{\textit{Llama-3.1-8B}} \\
ARC-C & \lagdmeanstd{55.06}{0.21} & \lagdmeanstd{55.69}{0.94} & \lagdbestmeanstd{57.14}{0.65} & \lagdmeanstd{56.48}{0.15} & \lagdmeanstd{55.40}{0.49} & \lagdmeanstd{55.89}{0.97} & \lagdmeanstd{56.17}{0.34} \\
GSM8K & \lagdmeanstd{42.10}{1.18} & \lagdmeanstd{43.34}{1.33} & \lagdmeanstd{40.91}{0.69} & \lagdmeanstd{44.45}{0.69} & \lagdmeanstd{44.65}{0.67} & \lagdmeanstd{44.73}{1.45} & \lagdbestmeanstd{45.06}{0.50} \\
IFEval & \lagdmeanstd{15.22}{0.21} & \lagdmeanstd{13.06}{3.01} & \lagdmeanstd{8.63}{0.93} & \lagdmeanstd{11.77}{0.28} & \lagdmeanstd{15.22}{0.11} & \lagdmeanstd{13.12}{1.11} & \lagdbestmeanstd{16.14}{1.48} \\
\bottomrule
\end{tabular*}
}
\caption{Comparison with representative selectors over three training seeds. Each entry reports the mean followed by the sample standard deviation. Bold denotes the highest mean for each model and benchmark. The final column reports unconstrained LAGD for Qwen and LAGD-Long for Llama.}
\label{tab:selector-comparison}
\end{table*}

The gold response specifies a desired output correction, but not a
target state for every intermediate layer. We therefore use it only to
construct the endpoint. For each gold token $z_{p_j+1}$, we adjust the final hidden state $\mathbf h_{L,p_j}$ supplied to the output head along the negative gradient of the token's cross-entropy loss
\[
\mathbf h_{L,p_j}^{+}
=
\mathbf h_{L,p_j}
-
\alpha \mathbf W_{\rm out}^{\top}
\left(
{\rm softmax}(\mathbf W_{\rm out}\mathbf h_{L,p_j})
-
\mathbf e_{z_{p_j+1}}
\right).
\]
Here $\mathbf e_z$ is the vocabulary one-hot vector and $\alpha>0$ is a
shared correction scale. Let $\mathbf H_L^+$ be the centered matrix whose
rows are the corrected states. Its dominant subspace defines the
label-anchored endpoint
\[
Y(x,y)
=
{\rm TopSub}_r(\mathbf H_L^+)
\in{\rm Gr}(r,d).
\]
This correction is computed algebraically from the forward logits and
output head, without model-parameter gradients or Transformer
backpropagation.

Because the label supplies no intermediate targets, we connect
$[\mathbf U_0]$ and $Y(x,y)$ with the shortest Grassmann geodesic and sample it
on the depth grid, using the canonical metric and its associated
logarithm and exponential maps
\cite{edelman1998geometry,absil2008optimization,bendokat2024grassmann}:
\[
\gamma_Y(s)
=
{\rm Exp}_{[\mathbf U_0]}
\left(s\,{\rm Log}_{[\mathbf U_0]}Y(x,y)\right).
\]
At depth $i$, the reference is $G_i^Y=\gamma_Y(s_i)$, where
$s_i=i/L$ and $\Delta s=1/L$.
Collecting these points gives
$G^Y=(G_0^Y,\ldots,G_L^Y)$ on the same depth grid as
$\Gamma_{x,y}$. This minimum-energy reference connects the endpoints without unnecessary detours or assumptions about which layers should exhibit greater representational changes.

\subsection{Complementary Endpoint and Interior Discrepancies}
\label{sec:endpoint_interior}
\label{sec:bending_score}
\label{sec:trajectory_discrepancy}
\label{sec:selection_score}

We compare $[\mathbf U_i]$ with $G_i^Y$ at each depth and align all resulting
residuals in the tangent space at $[\mathbf U_0]$:
\[
\mathbf R_i
=
{\rm Log}_{G_i^Y}([\mathbf U_i]),
\qquad
\mathbf Z_i
=
{\rm PT}^{\gamma_Y}_{G_i^Y\rightarrow[\mathbf U_0]}(\mathbf R_i).
\]
The aligned sequence $\mathbf Z=(\mathbf Z_0,\ldots,\mathbf Z_L)$, with $\mathbf Z_0=\mathbf 0$, contains both
the final residual gap and the interior path deviation. We score these
two aspects separately.

\paragraph{Endpoint mismatch.}
The endpoint component is
\[
E_{\rm end}(x,y)
=
\|\mathbf Z_L\|_F^2
=
d_{\mathrm{Gr}}^2
\left(
 [\mathbf U_L],Y(x,y)
\right).
\]
It measures the squared distance from the final response
subspace to the label-anchored endpoint.

\paragraph{Low-frequency interior deviation.}
To separate interior shape from the endpoint displacement, we subtract
the linear interpolation between $\mathbf 0$ and $\mathbf Z_L$:
\[
\mathbf q_i
=
\mathbf Z_i-s_i\mathbf Z_L,
\qquad
\mathbf q_0=\mathbf q_L=\mathbf 0.
\]
\looseness=-1 Since $\mathbf q$ vanishes at both endpoints, we use the sine eigenmodes of the discrete Dirichlet Laplacian on the uniform depth grid
\cite{strang2007computational}. We retain the first $K$ modes $\{(\phi_k,\lambda_k)\}_{k=1}^K$, $1\leq K\leq L-1$, to emphasize deviations that persist across layers. Their tangent-vector
coefficients are
\[
\mathbf C_k
:=
\langle \mathbf q,\phi_k\rangle_{\Delta s}
:=
\Delta s\sum_{i=1}^{L-1}\phi_k(i)\mathbf q_i.
\]
The interior energy is
\[
E_{\rm bend}(x,y)
=
\sum_{k=1}^{K}
\frac{\|\mathbf C_k\|_F^2}{\epsilon+\lambda_k}.
\]
Here $\epsilon>0$ stabilizes the weighting. The theoretical analysis
below identifies this weighting as a truncated, regularized discrete
$H^{-1}$-type energy of the detrended residual.

\paragraph{Selection score.}
We combine the two complementary energies after a log transform and
candidate-set standardization:
\[
S_{\boldsymbol{\theta},\mathcal C}(x,y)
=
\sum_{a\in\{{\rm end},{\rm bend}\}}
z_{\mathcal C}
\left(\log(E_a(x,y)+\delta)\right),
\]
where $z_{\mathcal C}$ denotes standardization over the candidate set
and $\delta>0$ is a stabilizer; a zero-variance component contributes
zero. The logarithm compresses the potentially heavy-tailed energy
scales, while candidate-set standardization makes the two components comparable. A high score can reflect a large endpoint mismatch, a persistent interior deviation, or both. Section~\ref{sec:experiments} evaluates whether prioritizing high-scoring examples improves downstream performance.

\section{Theoretical Analysis}
\label{sec:theory}

\begin{algorithm}[!t]
\caption{LAGD Scoring}
\label{alg:lagd}
\small
\begin{algorithmic}[1]
\renewcommand{\algorithmicrequire}{\textbf{Input:}}
\renewcommand{\algorithmicensure}{\textbf{Output:}}
\REQUIRE Model $f_{\boldsymbol{\theta}}$, candidates $\mathcal C$, rank $r$; correction
scale $\alpha$, modes $K$, stabilizers $\epsilon,\delta$
\ENSURE Scores $\{S_{\boldsymbol{\theta},\mathcal C}(c)\}_{c\in\mathcal C}$
\FORALL{$c=(x,y)\in\mathcal C$}
    \STATE \hspace{-\algorithmicindent}
    \textcolor[RGB]{44,92,157}{\textbf{Endpoint score}}
    \STATE Collect $\{\mathbf h_{i,p_j}\}_{i,j}$ with one forward pass
    \STATE $\mathbf H_i\leftarrow{\rm Center}([\mathbf h_{i,p_j}]_j),\quad
    [\mathbf U_i]\leftarrow{\rm TopSub}_r(\mathbf H_i)$
    \STATE Correct final states with gold tokens at scale $\alpha$
    \STATE $\mathbf H_L^+\leftarrow{\rm Center}([\mathbf h_{L,p_j}^{+}]_j),\quad
    Y\leftarrow{\rm TopSub}_r(\mathbf H_L^+)$
    \STATE $G_i^Y\leftarrow{\rm Exp}_{[\mathbf U_0]}
    (s_i{\rm Log}_{[\mathbf U_0]}Y)$
    \STATE $\mathbf R_i\leftarrow{\rm Log}_{G_i^Y}([\mathbf U_i]),\quad
    \mathbf Z_i\leftarrow{\rm PT}^{\gamma_Y}_{G_i^Y\rightarrow[\mathbf U_0]}(\mathbf R_i)$
    \STATE
    $E_{\rm end}(c)\leftarrow\|\mathbf Z_L\|_F^2$
    \STATE \hspace{-\algorithmicindent}
    \textcolor[RGB]{44,92,157}{\textbf{Bending score}}
    \STATE $\mathbf q_i\leftarrow\mathbf Z_i-s_i\mathbf Z_L,\quad
    \mathbf C_k\leftarrow\Delta s\sum_{i=1}^{L-1}\phi_k(i)\mathbf q_i$
    \STATE
    $E_{\rm bend}(c)\leftarrow
    \displaystyle\sum_{k=1}^{K}
    \frac{\|\mathbf C_k\|_F^2}{\epsilon+\lambda_k}$
\ENDFOR
\FORALL{$c\in\mathcal C$}
    \STATE \hspace{-\algorithmicindent}
    \textcolor[RGB]{44,92,157}{\textbf{Final score}}
    \FORALL{$a\in\{{\rm end},{\rm bend}\}$}
        \STATE
        $\widetilde E_a(c)\leftarrow
        z_{\mathcal C}\!\left(\log(E_a(c)+\delta)\right)$
    \ENDFOR
    \STATE
    $S_{\boldsymbol{\theta},\mathcal C}(c)\leftarrow
    \widetilde E_{\rm end}(c)+\widetilde E_{\rm bend}(c)$
\ENDFOR
\RETURN $\{S_{\boldsymbol{\theta},\mathcal C}(c)\}_{c\in\mathcal C}$
\end{algorithmic}
\end{algorithm}

We provide a discrete Sobolev interpretation of the bending component
introduced in the previous section. For the aligned residual sequence
$\mathbf Z$, we first introduce a variation functional $V(\cdot)$ and identify it
with the first-order Sobolev seminorm of a piecewise-linear interpolation.
We then show that endpoint detrending separates the minimum variation
imposed by the terminal displacement from the remaining interior
variation. Finally, a discrete Dirichlet spectral representation
characterizes both $V(\mathbf q)$ and the low-frequency bending energy
$E_{\rm bend}$.

\subsection{Sobolev Variation of the Residual Trajectory}

Sobolev seminorms quantify the regularity and variation of vector-valued
functions. We use their discrete counterpart to analyze the aligned
residual sequence defined in the previous section.

\paragraph{Definition 1 (Discrete Sobolev variation).}
Let $E=T_{[\mathbf U_0]}{\rm Gr}(r,d)$ be the common tangent space, equipped
with the Frobenius inner product. On the grid $s_i=i/L$ with
$\Delta s=1/L$, for $\mathbf X=(\mathbf X_0,\ldots,\mathbf X_L)\in E^{L+1}$, define
\[
V(\mathbf X)
=
\Delta s\sum_{i=1}^{L}
\left\|
\frac{\mathbf X_i-\mathbf X_{i-1}}{\Delta s}
\right\|_F^2.
\]
If $\bar{\mathbf X}$ denotes the piecewise-linear interpolation satisfying
$\bar{\mathbf X}(s_i)=\mathbf X_i$, then
\[
V(\mathbf X)=\left\|\bar{\mathbf X}\right\|_{H^1(0,1;E)}^2.
\]
Thus, $V(\mathbf X)$ is exactly the first-order Sobolev variation of the
interpolated sequence.

\subsection{Endpoint--Interior Variation Decomposition}

Recall that the method removes the endpoint-induced linear bridge by
setting
\[
\mathbf e=\mathbf Z_L,
\qquad
\mathbf b_i=s_i\mathbf e,
\qquad
\mathbf q_i=\mathbf Z_i-\mathbf b_i,
\]
so that $\mathbf q_0=\mathbf q_L=\mathbf 0$.

\paragraph{Proposition 1 (Endpoint--interior decomposition).}
For the above detrending,
\[
V(\mathbf Z)
=
\|\mathbf Z_L\|_F^2+V(\mathbf q)
=
E_{\rm end}+V(\mathbf q).
\]
Moreover, $\mathbf b_i=s_i\mathbf Z_L$ is the unique minimizer of $V$ among all
common-frame sequences with endpoints $\mathbf 0$ and $\mathbf Z_L$. Hence
$E_{\rm end}$ is the minimum variation imposed by the endpoint mismatch,
whereas $V(\mathbf q)$ is the remaining interior variation. Appendix~\ref{app:proof-one} gives the proof.

\subsection{Spectral Interpretation of the Bending Energy}

Let $E=T_{[\mathbf U_0]}{\rm Gr}(r,d)$ as above, and define the
finite-dimensional space of tangent-space-valued grid functions with
homogeneous Dirichlet boundary values by
\[
\mathcal H_0
:=
\left\{
\mathbf A=(\mathbf A_0,\ldots,\mathbf A_L)\in E^{L+1}:
\mathbf A_0=\mathbf A_L=\mathbf 0
\right\}.
\]
We equip $\mathcal H_0$ with the weighted inner product
\[
\langle \mathbf A,\mathbf B\rangle_{\Delta s}
=
\Delta s\sum_{i=1}^{L-1}\langle \mathbf A_i,\mathbf B_i\rangle_F.
\]
Write $\|\mathbf A\|_{\Delta s}^2=\langle \mathbf A,\mathbf A\rangle_{\Delta s}$.
The positive discrete Dirichlet Laplacian
$\Delta_D:\mathcal H_0\to\mathcal H_0$ acts componentwise as
\[
(\Delta_D\mathbf A)_i
=
\frac{2\mathbf A_i-\mathbf A_{i-1}-\mathbf A_{i+1}}{(\Delta s)^2},
\qquad 1\leq i\leq L-1,
\]
with $(\Delta_D\mathbf A)_0=(\Delta_D\mathbf A)_L=\mathbf 0$.
The scalar depth modes $\phi_k$ form an orthonormal basis of the
scalar zero-boundary grid functions and, under the same stencil, satisfy
$\Delta_D\phi_k=\lambda_k\phi_k$, ordered by
$0<\lambda_1<\cdots<\lambda_{L-1}$. Since $\Delta_D$ acts independently
on each coordinate of $E$, every $\mathbf q\in\mathcal H_0$ has the
unique expansion
\[
\mathbf q_i
=
\sum_{k=1}^{L-1}\phi_k(i)\mathbf C_k.
\]
Here
$\mathbf C_k:=\Delta s\sum_{i=1}^{L-1}\phi_k(i)\mathbf q_i\in E$ is
the same tangent-matrix coefficient used in the method.

\paragraph{Proposition 2 (Spectral characterization).}
The detrended variation satisfies the exact identity
\[
V(\mathbf q)
=
\langle \mathbf q,\Delta_D\mathbf q\rangle_{\Delta s}
=
\sum_{k=1}^{L-1}\lambda_k\|\mathbf C_k\|_F^2.
\]
For $1\leq K\leq L-1$ and $\epsilon>0$, let $P_K:\mathcal H_0\to
\mathcal H_0$ denote the orthogonal projection in the depth coordinate
onto $\operatorname{span}\{\phi_1,\ldots,\phi_K\}$, acting identically on
$E$, and let $\mathbf I$ be the identity on $\mathcal H_0$. Then
\[
E_{\rm bend}
=
\left\|
(\epsilon\mathbf I+\Delta_D)^{-1/2}P_K\mathbf q
\right\|_{\Delta s}^2.
\]
Thus, $E_{\rm bend}$ is a truncated, regularized discrete
$H^{-1}$-type energy. Since $(\epsilon+\lambda_k)^{-1}$ decreases with
mode frequency, lower-frequency deviations contribute more than
higher-frequency deviations with equal modal coefficient energy. Appendix~\ref{app:proof-two} gives the derivation.

\section{Experiments}
\label{sec:experiments}

We ask whether LAGD (1) improves complementary downstream capabilities across model families, (2) offers a favorable end-to-end performance--cost trade-off, and (3) contributes beyond response-length allocation and benefits from its proposed trajectory design.

\subsection{Experimental Setup}

\paragraph{Models and Data.} We evaluate LAGD on Qwen3-8B-Base \cite{yang2025qwen3} and Llama-3.1-8B \cite{dubey2024llama} using cleaned Alpaca data \cite{taori2023alpaca}. All selected subsets are trained with the same LoRA-based fine-tuning protocol \cite{hu2022lora}. After tokenization and removal of examples with fewer than five supervised response tokens, we construct a fixed stream of 50,700 examples for each model, organized into 507 candidate groups of 100. Full trains on the complete stream, whereas each online selector chooses 10 examples per group, for a total of 5,070 training examples. We use a common 10\% selection budget for all online selectors. Appendix~\ref{app:budget-sensitivity} reports a single-run sensitivity analysis of unconstrained LAGD across selection rates from 1\% to 20\%.

\paragraph{Evaluation and Benchmarks.} Using lm-evaluation-harness \cite{evalharness}, we evaluate scientific reasoning with 0-shot normalized accuracy on ARC-Challenge \cite{clark2018arc}, mathematical reasoning with 8-shot chain-of-thought prompting \cite{wei2022chain} and flexible-extract exact match on GSM8K \cite{cobbe2021gsm8k}, and instruction following with 0-shot prompt-level strict accuracy on IFEval \cite{zhou2023ifeval}.

\paragraph{Baselines.} We compare with Full and Random, Max-Grad based on the GraNd gradient-norm principle \cite{paul2021data}, GREATS \cite{wang2024greats}, UDS \cite{zou2025uds}, and T-SHIRT \cite{fu2025tshirt}. Max-Grad uses a terminal-gradient proxy, while LAGD remains entirely forward-only. GREATS uses 64 held-out Alpaca examples solely to compute its validation-gradient signal; these examples are never used for parameter updates or downstream evaluation.

\subsection{Main Results}

Unless otherwise stated, LAGD uses rank-$4$ response subspaces from nine ordered, depth-spanning layers, a canonical Grassmann-geodesic reference, and the joint standardized endpoint--interior score. Scoring uses the complete supervised response and requires no parameter gradients. On Qwen, we select the 10 highest-scoring examples per group. On Llama, LAGD-Long reserves more slots for longer responses and applies the same score within each length stratum. The allocation rule was fixed before downstream evaluation.

\begin{figure}[!t]
\centering
\includegraphics[width=\columnwidth]{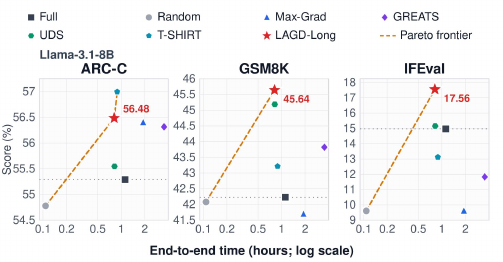}
\caption{Single-seed benchmark-level performance efficiency trade-offs on Llama-3.1-8B. Each panel plots benchmark scores from comparable single-seed runs against recorded end-to-end selection and training time; lower time and higher score are better.}
\label{fig:benchmark-speed-tradeoff}
\end{figure}

\paragraph{Overall Comparison.} Table~\ref{tab:selector-comparison} reports results over three training seeds. The reported LAGD variants---unconstrained LAGD on Qwen and LAGD-Long on Llama---achieve the highest mean on GSM8K and IFEval for both model families, leading four of six model--benchmark comparisons and exceeding Full's mean in all six. On both models, the GSM8K lead over the best baseline is smaller than LAGD's standard deviation across seeds. Max-Grad leads ARC-C on both models, indicating that LAGD's main gains lie in mathematical reasoning and instruction following.

On Qwen, unconstrained LAGD obtains $86.96\pm0.61$ on GSM8K and $42.76\pm0.65$ on IFEval, exceeding the strongest non-LAGD means by 0.18 and 0.99 points and Full by 3.66 and 12.20 points, respectively. Its ARC-C score ($62.96\pm0.24$) is 0.59 points above Full, nearly identical to GREATS ($+0.02$), and 1.12 points below Max-Grad. On Llama, LAGD-Long reaches $45.06\pm0.50$ on GSM8K and $16.14\pm1.48$ on IFEval, surpassing the strongest non-LAGD means by 0.33 and 0.92 points and Full by 2.96 and 0.93 points. Its ARC-C score ($56.17\pm0.34$) remains 1.11 points above Full and 0.97 below Max-Grad. However, Max-Grad requires gradient scoring and takes 1.910 hours on Llama---slower than Full and $2.35\times$ slower than LAGD-Long---making LAGD the stronger overall performance--efficiency trade-off.

  \begin{figure}[!t]
    \centering
    \includegraphics[width=\columnwidth]{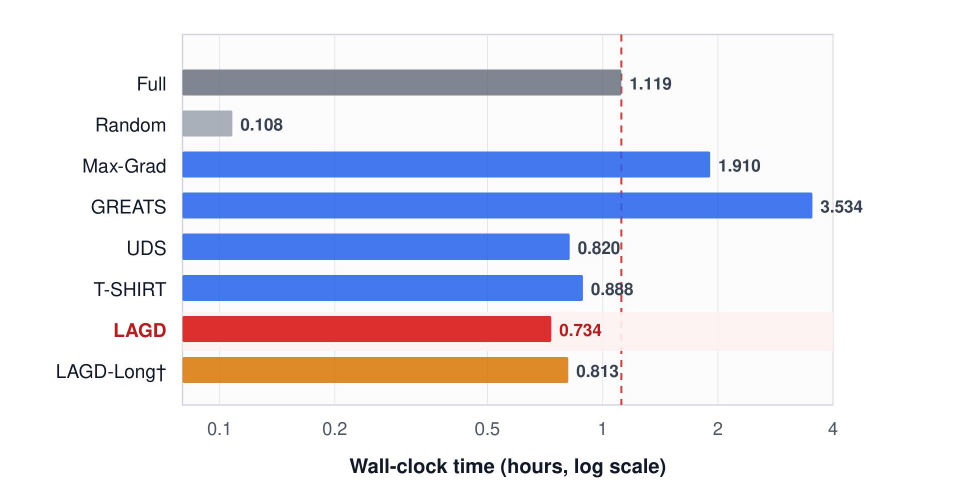}
    \caption{End-to-end runtime on Llama-3.1-8B.}
    \label{fig:runtime-llama-log}
  \end{figure}

\paragraph{Response-Length-Aware Comparison.} Response length can be a strong instruction-tuning selection signal~\cite{zhao2024long}. LAGD-Pool allocates slots according to the candidate-pool profile, while unconstrained LAGD ranks each candidate group globally. Motivated by prior findings that Llama~3 benefits from fine-tuning on longer examples~\cite{xia2025rethinking}, we evaluate LAGD-Long. To isolate the contribution of geometric ranking, we compare it with Random-Long under identical per-round length allocations. Random-LAGD and Random-Long copy the corresponding LAGD variant's per-round quotas but sample randomly within each stratum. Candidate order, selection budget, LoRA initialization, and length allocation are therefore fixed within each matched comparison, leaving within-stratum ranking as the principal intervention.

\begin{table}[!t]
\centering
{\small
\renewcommand{\arraystretch}{1.16}
\setlength{\tabcolsep}{4pt}
\begin{tabular*}{\columnwidth}{@{\extracolsep{\fill}}lrrr@{}}
\toprule
Selector & ARC-C & GSM8K & IFEval \\
\midrule
\multicolumn{4}{@{}l}{\textit{Pool-like profile}} \\
Random & 54.78 & 42.08 & 9.61 \\
\textbf{LAGD-Pool} & \textbf{56.14} & \textbf{43.52} & \textbf{17.01} \\
\addlinespace[5pt]
\multicolumn{4}{@{}l}{\textit{Short-response profile}} \\
GREATS & 56.31 & \textbf{43.82} & 11.83 \\
Random-LAGD & 57.17 & 42.68 & 11.46 \\
\textbf{LAGD} & \textbf{57.68} & 43.75 & \textbf{13.86} \\
\addlinespace[5pt]
\multicolumn{4}{@{}l}{\textit{Long-response profile}} \\
UDS & 55.55 & 45.19 & 15.16 \\
Random-Long & 56.46 & 44.81 & 15.71 \\
\textbf{LAGD-Long} & \textbf{56.48} & \textbf{45.64} & \textbf{17.56} \\
\bottomrule
\end{tabular*}
}
\caption{Single-seed response-length controls on Llama-3.1-8B. Matched random baselines preserve the corresponding per-round bin quotas and randomize only within strata. Bold scores denote the best result in each profile group.}
\label{tab:length-control}
\end{table}

\begin{figure}[!b]
\centering
\includegraphics[width=\columnwidth]{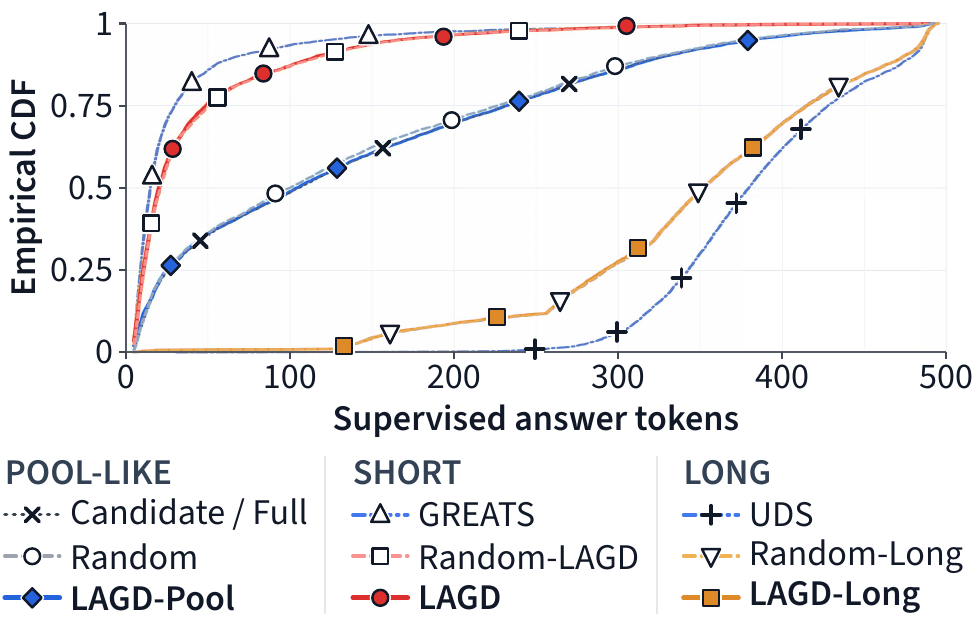}
 \caption{Empirical CDFs of supervised response length on Llama-3.1-8B. Right-shifted curves indicate longer responses. Candidate/ Full, Random, and LAGD-Pool are pool-like; GREATS, LAGD, and Random-LAGD favor short responses; and UDS and LAGD-Long favor long responses. The near overlap of LAGD and Random-LAGD confirms their matched per-round length allocation.}
\label{fig:response-length}
\end{figure}

Figure~\ref{fig:response-length} confirms the response-length regimes, while Table~\ref{tab:length-control} compares performance under matched allocations. LAGD outperforms Random-LAGD by 0.51, 1.07, and 2.40 points on ARC-C, GSM8K, and IFEval. LAGD-Long matches Random-Long on ARC-C ($+0.02$) while gaining 0.83 and 1.85 points on GSM8K and IFEval, and LAGD-Pool also outperforms Random on all three tasks. These results demonstrate gains beyond response-length allocation.

\subsection{Computational Efficiency}

On Llama, default LAGD completes selection and training in 0.734 hours, yielding a $1.52\times$ speedup over Full. LAGD-Long, the configuration reported in the main comparison, takes 0.813 hours and remains $1.38\times$ faster than Full. Both configurations are faster than every other model-aware selector. In particular, Max-Grad requires 1.910 hours: despite its ARC-C advantage, it is slower than Full and about $2.35\times$ slower than LAGD-Long. Figure~\ref{fig:benchmark-speed-tradeoff} pairs each method's benchmark score from a comparable single-seed run with its recorded end-to-end runtime under the same experimental protocol. In this comparison, LAGD-Long lies on the empirical Pareto frontier for all three benchmarks and attains the highest GSM8K and IFEval scores. These are descriptive point estimates rather than estimates of cross-seed or runtime variability. The same runtime pattern holds on Qwen, where unconstrained LAGD takes 0.794 hours, provides a $1.56\times$ speedup over Full, and is the fastest model-aware selector, narrowly ahead of UDS (0.800 hours) and faster than T-SHIRT (0.929), Max-Grad (1.860), and GREATS (5.900).

\subsection{Additional Analysis}

\paragraph{Ablation studies.}
We ablate the layer trajectory, score components, subspace rank, and geometric design on \mbox{Llama-3.1-8B} while holding initialization, candidate order, selection budget, training, and evaluation fixed. The reference uses rank $r=4$, nine depth-spanning layers in their natural order, the joint score, a Grassmann-geodesic reference, and inverse-Laplacian mode weights.

\begin{table}[!t]
\centering
{\small
\renewcommand{\arraystretch}{1.16}
\setlength{\tabcolsep}{2.5pt}
\begin{tabular*}{\columnwidth}{@{\extracolsep{\fill}}lrrr@{}}
\toprule
Setting & ARC-C / $\Delta$ & GSM8K / $\Delta$ & IFEval / $\Delta$ \\
\midrule
\textbf{LAGD} & \textbf{57.68} & \textbf{43.75} & \textbf{13.86} \\
\addlinespace[5pt]
\multicolumn{4}{@{}l}{\textit{Layer trajectory}} \\
\quad 3 layers & $-1.96$ & $-2.96$ & $+0.56$ \\
\quad 5 layers & $-0.85$ & $-0.23$ & $-1.85$ \\
\quad Early-biased 9 & $+0.26$ & $-1.67$ & $-1.48$ \\
\quad Late-biased 9 & $-2.13$ & $-0.54$ & $+1.11$ \\
\quad Shuffled uniform 9 & $-1.11$ & $-1.07$ & $-1.85$ \\
\addlinespace[5pt]
\multicolumn{4}{@{}l}{\textit{Score component}} \\
\quad $S_{\mathrm{end}}$ only & $-1.11$ & $-2.81$ & $-0.74$ \\
\quad $S_{\mathrm{bend}}$ only & $-1.11$ & $+0.83$ & $-0.92$ \\
\addlinespace[5pt]
\multicolumn{4}{@{}l}{\textit{Subspace rank}} \\
\quad $r=2$ & $-1.28$ & $-0.31$ & $-0.92$ \\
\quad $r=8$ & $-0.34$ & $-1.45$ & $-0.18$ \\
\addlinespace[5pt]
\multicolumn{4}{@{}l}{\textit{Geometric control}} \\
\quad Procrustes linear + QR & $+0.00$ & $-0.16$ & $-2.03$ \\
\quad Uniform mode weights & $-0.85$ & $+0.15$ & $-0.92$ \\
\bottomrule
\end{tabular*}
}
\caption{LAGD component ablations on Llama-3.1-8B. The first row gives the reference score; other rows give signed changes from that reference.}
\label{tab:ablation}
\end{table}

\paragraph{Ablation findings.} Shuffling the same nine layers reduces all benchmarks, and the five-layer alternative also remains below the reference throughout. The joint score is strongest on ARC-C and IFEval, while the interior-only score is strongest on GSM8K. Adding the interior term improves all three scores over endpoint-only ranking (+2.81 on GSM8K). Rank $r=4$ is strongest among all tested ranks, and the default geodesic and inverse-Laplacian design matches or exceeds its controls in five of six comparisons.

\section{Conclusion}
We introduced Label-Anchored Geodesic Discrepancy (LAGD), a forward-efficient framework that selects instruction-tuning examples from their layerwise response trajectories. LAGD constructs a one-step label-anchored endpoint, uses the corresponding minimum-energy Grassmann geodesic as a reference, and combines endpoint mismatch with low-frequency interior deviation after removing the endpoint-induced trend. Across Qwen3-8B and Llama-3.1-8B, training on the selected 10\% outperforms full-data training in all evaluated model--benchmark pairs; it also provides a favorable end-to-end performance--cost trade-off. Matched response-length controls isolate the contribution of geometric ranking beyond allocation, and ablations support the proposed trajectory design. LAGD therefore turns layerwise detours from a label-anchored reference into a principled and efficient signal for deciding what a model should learn next.

\bibliographystyle{named}
\bibliography{ref}

\clearpage
\appendix

\section{Appendix Overview and Notation}
\label{app:scope}

The appendices give the mathematical derivations, implementation
details, and additional experiments for LAGD.  We first
make the response-subspace and label-target constructions explicit
(Section~\ref{app:subspace-target}).  We then give matrix formulas for
the Grassmann logarithm, exponential, geodesic, and transport operations
used by the score (Section~\ref{app:grassmann-computation}).
Section~\ref{app:theory-proofs} proves the endpoint--interior
decomposition and the spectral characterization stated in the main
paper, and derives useful truncation and stability bounds.
Section~\ref{app:score-properties} records invariances and clarifies what
candidate-set standardization changes.  Finally,
Sections~\ref{app:implementation}--\ref{app:limitations} provide an
implementation blueprint, audit the reported experimental comparisons,
and delimit the interpretation of the score.

\subsection{Indices, Spaces, and Operators}

For a prompt--response pair $(x,y)$, let
$\mathbf z=(z_0,\ldots,z_{T-1})$ be the complete token sequence.  If the
gold response contains $m$ supervised next-token predictions, their
input positions are
\[
 {\cal P}(x,y)=\{p_1,\ldots,p_m\},
 \qquad
 z_{p_j+1}\in y .
\]
The notation excludes prompt-only positions from all response matrices.
Layer index $i=0$ denotes the representation supplied to the first
Transformer block, and $i=L$ denotes the final representation supplied
to the output head.  When only a depth-spanning subset is recorded in an
implementation, $L$ in the geometric calculation denotes the number of
intervals in that ordered recorded grid, not necessarily the total
number of Transformer blocks.

All response subspaces have one shared rank $r$.  The centered response
matrix at depth $i$ is $\mathbf H_i\in\mathbb R^{m\times d}$, and an
orthonormal basis of its dominant right-singular subspace is
$\mathbf U_i\in\mathbb R^{d\times r}$.  The method uses the Grassmann
point $[\mathbf U_i]$, rather than a particular basis $\mathbf U_i$.
Consequently, replacing $\mathbf U_i$ by $\mathbf U_i\mathbf Q_i$ for
any $\mathbf Q_i\in O(r)$ changes no geometric quantity.

\begin{table*}[t]
\centering
\small
\setlength{\tabcolsep}{5pt}
\begin{tabular}{ll}
\toprule
Symbol & Meaning \\
\midrule
$(x,y)$, $\mathcal C$, $B$
& prompt--response example, current candidate set, and selection budget \\
$p_j$, $m$, $d$, $r$
& supervised prediction position, number of response tokens, hidden size,
and shared subspace rank \\
$i$, $L$, $s_i=i/L$, $\Delta s=1/L$
& depth-grid index, number of grid intervals, normalized depth, and grid
spacing \\
$\mathbf h_{i,p_j}$, $\mathbf H_i$
& token state and centered matrix of all supervised response states at
depth $i$ \\
$\mathbf U_i$, $[\mathbf U_i]$
& an orthonormal basis and its basis-independent Grassmann point \\
$\mathbf W_{\rm out}$, $\alpha$, $\mathbf H_L^+$, $Y$
& output matrix, label-correction scale, corrected final-state matrix,
and target subspace \\
$\gamma_Y$, $G_i^Y$
& shortest reference geodesic and its sample at depth $s_i$ \\
$\mathbf R_i$, $\mathbf Z_i$
& residual at $G_i^Y$ and that residual transported to
$T_{[\mathbf U_0]}\lagdGr(r,d)$ \\
$\mathbf e$, $\mathbf b_i$, $\mathbf q_i$
& terminal residual, minimum-variation bridge $s_i\mathbf e$, and
zero-boundary residual \\
$\phi_k$, $\lambda_k$, $\mathbf C_k$
& normalized Dirichlet depth mode, its eigenvalue, and tangent-matrix
coefficient \\
$\lagdEnd$, $\lagdBend$, $S_{\boldsymbol\theta,\mathcal C}$
& endpoint energy, low-frequency interior energy, and standardized LAGD
score \\
\bottomrule
\end{tabular}
\caption{Notation used in the appendices.  Every
$\mathbf Z_i$, $\mathbf q_i$, and $\mathbf C_k$ belongs to the same
finite-dimensional inner-product space
$E=T_{[\mathbf U_0]}\lagdGr(r,d)$.}
\label{tab:appendix-notation}
\end{table*}

\subsection{Admissible Examples and Fixed Rank}
\label{app:rank-feasibility}

Centering removes one row-space degree of freedom, so
$\operatorname{rank}(\mathbf H_i)\leq m-1$.  A nondegenerate rank-$r$
subspace therefore requires
\[
 m\geq r+1
\]
and at least $r$ nonzero singular directions at each recorded layer.
The main experiments remove examples with fewer than five supervised
response tokens and use $r=4$, satisfying the first condition.  If an
implementation encounters a numerical rank below $r$, it must use one
predeclared policy across every selector call: discard the example,
lower the global rank for the entire experiment, or complete the basis
with a deterministic numerical convention.  Adapting $r$ separately
for each candidate would place candidates on different Grassmann
manifolds and would invalidate direct score comparison.

The common rank is also what makes responses of different lengths
comparable.  The matrices $\mathbf H_i$ may have different row counts
across examples, but their dominant right-singular subspaces all lie in
the same $\lagdGr(r,d)$.  Length information can still influence the
quality of the estimated subspace and is explicitly controlled in the
matched response-length experiments; it is not represented by a change
in the dimension of the geometric state.

\subsection{Objects Available from One Teacher-Forced Pass}

The LAGD scoring pass is teacher forced.  It supplies, for each requested
depth and supervised response position,
\[
 \mathbf h_{i,p_j}
 \quad\text{and}\quad
 \boldsymbol\ell_{p_j}
 =\mathbf W_{\rm out}\mathbf h_{L,p_j},
\]
where $\boldsymbol\ell_{p_j}$ is the vocabulary-logit vector.  Gold
indices $z_{p_j+1}$ are part of the example.  These three objects are
sufficient to build the observed trajectory and label-anchored target.
No derivative of a Transformer activation with respect to a model
parameter is needed.  The multiplication by
$\mathbf W_{\rm out}^{\top}$ in the target correction is an algebraic
vector--Jacobian product for the final linear head; it does not retain
or traverse the Transformer computation graph.

The online dependence of the selector is important.  At round $t$, all
states, logits, target subspaces, and standardization statistics are
computed using $\boldsymbol\theta_t$ and the current candidate group
$\mathcal C_t$.  After training on the selected subset, the next group
is evaluated using $\boldsymbol\theta_{t+1}$.  Thus, a fixed example
could receive a different score at a later round even if its text were
unchanged: both the model-relative discrepancy and the pool-relative
calibration may have changed.

\section{Response Subspaces and the Label-Anchored Target}
\label{app:subspace-target}

\subsection{Centering and Dominant Right-Singular Subspaces}

Collect the supervised response states at depth $i$ as rows of
\[
 \mathbf X_i
 =
 \begin{bmatrix}
 \mathbf h_{i,p_1}^{\top}\\
 \vdots\\
 \mathbf h_{i,p_m}^{\top}
 \end{bmatrix}
 \in\mathbb R^{m\times d}.
\]
With $\mathbf 1_m$ the all-ones vector, define the centering projector
\[
 \mathbf P_m
 =
 \mathbf I_m-\frac{1}{m}\mathbf 1_m\mathbf 1_m^\top,
 \qquad
 \mathbf H_i=\mathbf P_m\mathbf X_i .
\]
The matrix $\mathbf P_m$ is symmetric and idempotent,
$\mathbf P_m\mathbf 1_m=\mathbf 0$, and has rank $m-1$.
Hence, $\mathbf H_i$ contains within-response variation while discarding
the mean response state.

\paragraph{Lemma 1 (rank and translation properties).}
For every depth $i$,
\[
 \operatorname{rank}(\mathbf H_i)
 \leq \min\{m-1,d\}.
\]
Moreover, adding the same vector $\mathbf a\in\mathbb R^d$ to every
response state leaves the centered matrix unchanged:
\[
 \lagdCenter(\mathbf X_i+\mathbf 1_m\mathbf a^\top)
 =\mathbf H_i .
\]

\paragraph{Proof.}
The rank bound follows from
$\operatorname{rank}(\mathbf P_m)=m-1$ and the rank inequality for a
matrix product.  For the second statement,
\[
 \mathbf P_m(\mathbf X_i+\mathbf 1_m\mathbf a^\top)
 =\mathbf P_m\mathbf X_i+
  (\mathbf P_m\mathbf 1_m)\mathbf a^\top
 =\mathbf H_i .
\]
\hfill$\square$

Let a compact singular value decomposition be
\[
 \mathbf H_i
 =
 \mathbf A_i\boldsymbol\Sigma_i\mathbf V_i^\top,
 \qquad
 \sigma_{i,1}\geq\cdots\geq\sigma_{i,\rho_i}>0 .
\]
When $\rho_i\geq r$, an admissible basis is
$\mathbf U_i=\mathbf V_i(:,1\!:\!r)$.  The Eckart--Young theorem gives
\[
 \min_{\operatorname{rank}(\mathbf M)\leq r}
 \|\mathbf H_i-\mathbf M\|_F^2
 =
 \sum_{j>r}\sigma_{i,j}^2,
\]
and the row-space component retained by the minimizer is precisely
$\operatorname{span}(\mathbf U_i)$.  If
$\sigma_{i,r}>\sigma_{i,r+1}$, this dominant subspace is unique even
though its orthonormal basis is not.  With a repeated singular value at
the truncation boundary, several equally optimal subspaces exist; a
deterministic SVD convention is then needed for reproducibility.

\paragraph{Lemma 2 (basis and row-order invariance).}
The point $[\mathbf U_i]\in\lagdGr(r,d)$ is unchanged by rotating an
orthonormal basis.  It is also unchanged by applying any common
permutation to the rows of $\mathbf X_i$ before centering.

\paragraph{Proof.}
The first statement is the quotient definition of the Grassmann
manifold.  For the second, let $\boldsymbol\Pi$ be a permutation matrix.
Because
$\boldsymbol\Pi\mathbf 1_m=\mathbf 1_m$,
$\boldsymbol\Pi\mathbf P_m=\mathbf P_m\boldsymbol\Pi$, and therefore
\[
 (\mathbf P_m\boldsymbol\Pi\mathbf X_i)^\top
 (\mathbf P_m\boldsymbol\Pi\mathbf X_i)
 =
 \mathbf X_i^\top\mathbf P_m\mathbf X_i
 =
 \mathbf H_i^\top\mathbf H_i .
\]
The right-singular subspaces are the eigenspaces of this common Gram
matrix.
\hfill$\square$

Row-order invariance is useful for isolating response-level structure,
but it also identifies a limitation: within a single layer, LAGD does
not encode the order of the response tokens.  The trajectory retains
the ordered evolution across model depth, not token order within the
response-state cloud.

\subsection{Deriving the Final-State Label Correction}
\label{app:target-gradient}

For one supervised token with final state $\mathbf h$, gold class $y$,
logits $\boldsymbol\ell=\mathbf W_{\rm out}\mathbf h$, and probabilities
$\mathbf p=\operatorname{softmax}(\boldsymbol\ell)$, the cross-entropy is
\[
\begin{aligned}
 \ell_y(\mathbf h)
 &=
 -\log p_y\\
 &=
 -\mathbf e_y^\top\mathbf W_{\rm out}\mathbf h
 +\log\sum_v
 \exp(\mathbf e_v^\top\mathbf W_{\rm out}\mathbf h).
\end{aligned}
\]
Differentiating with respect to the representation, rather than model
parameters, gives
\[
 \nabla_{\mathbf h}\ell_y(\mathbf h)
 =
 \mathbf W_{\rm out}^{\top}
 (\mathbf p-\mathbf e_y).
\]
The target construction in the main paper is exactly the explicit
negative-gradient step
\[
 \mathbf h^+
 =
 \mathbf h-\alpha\nabla_{\mathbf h}\ell_y(\mathbf h).
\]
It uses the label only through the one-hot vector $\mathbf e_y$ and uses
the current model through its probability vector and output matrix.
Thus, the correction is both label anchored and model relative.

\paragraph{Proposition 3 (local loss decrease).}
Let
\[
 \mathbf C(\mathbf p)
 =
 \operatorname{Diag}(\mathbf p)-\mathbf p\mathbf p^\top
\]
and suppose
$\|\mathbf W_{\rm out}^\top\mathbf C(\mathbf p)
\mathbf W_{\rm out}\|_2\leq\beta$
along the correction segment.  Writing
$\mathbf g=\nabla_{\mathbf h}\ell_y(\mathbf h)$, the corrected state
satisfies
\[
 \ell_y(\mathbf h-\alpha\mathbf g)
 \leq
 \ell_y(\mathbf h)
 -\alpha\left(1-\frac{\beta\alpha}{2}\right)
 \|\mathbf g\|_2^2 .
\]
In particular, any $0<\alpha<2/\beta$ decreases the token loss unless
$\mathbf g=\mathbf 0$.

\paragraph{Proof.}
The cross-entropy Hessian in final-state coordinates is
\[
 \nabla_{\mathbf h}^2\ell_y(\mathbf h)
 =
 \mathbf W_{\rm out}^\top
 \mathbf C(\mathbf p)
 \mathbf W_{\rm out}.
\]
The assumed operator-norm bound makes the loss $\beta$-smooth along the
segment.  The descent lemma with displacement
$-\alpha\mathbf g$ yields
\[
 \ell_y(\mathbf h-\alpha\mathbf g)
 \leq
 \ell_y(\mathbf h)
 -\alpha\|\mathbf g\|_2^2
 +\frac{\beta\alpha^2}{2}\|\mathbf g\|_2^2,
\]
which is the claimed inequality.
\hfill$\square$

Since $\|\mathbf C(\mathbf p)\|_2\leq 1$, the conservative global choice
$\beta=\|\mathbf W_{\rm out}\|_2^2$ is sufficient for the premise,
although it need not be tight.  Proposition 3 explains the directional
meaning of the target: before projection to a subspace, every corrected
token state moves in a direction that locally improves its own gold
likelihood.  The proposition is not a claim that the subspace distance
equals loss reduction, nor that the same $\alpha$ is an optimal
parameter-update step.

\subsection{Constructing the Target Subspace}

Stack the corrected token states as
$\mathbf X_L^+\in\mathbb R^{m\times d}$ and center them:
\[
 \mathbf H_L^+
 =
 \mathbf P_m\mathbf X_L^+ .
\]
The label-anchored target is
\[
 Y(x,y)
 =
 [\lagdTopSub_r(\mathbf H_L^+)]
 \in\lagdGr(r,d).
\]
Centering after the correction is essential.  The token gradients may
share a response-wide component, and retaining that component would
make the target depend on the mean shift that was intentionally removed
from every observed state.  Applying the same centering operator before
extracting both observed and corrected subspaces keeps the two
constructions comparable.

The endpoint is local in two distinct senses.  First, it is generated by
one step in final-state space; it is not the hidden representation of a
separately trained oracle.  Second, it depends on the current model's
probabilities.  An already well-predicted token has
$\mathbf p\approx\mathbf e_y$ and receives a small correction, whereas a
confidently wrong token can induce a larger direction through
$\mathbf W_{\rm out}^{\top}(\mathbf p-\mathbf e_y)$.

\subsection{The Role of the Correction Scale}
\label{app:alpha-role}

The shared scalar $\alpha$ controls how far label information moves the
target away from the observed final-state cloud.  Two limiting cases
clarify its role.

\paragraph{Vanishing correction.}
If $\alpha=0$, then $\mathbf H_L^+=\mathbf H_L$ and
$Y=[\mathbf U_L]$.  Consequently, $\lagdEnd=0$ for every candidate.
The remaining reference connects the initial and observed final
subspaces but is no longer label anchored.  A strictly positive scale is
therefore necessary for the endpoint component to express unresolved
label-relative discrepancy.

\paragraph{Excessive correction.}
For very large $\alpha$, the corrected state cloud can be dominated by
output-head directions rather than by a local adjustment of the current
representation.  The dominant subspace can cross singular-value
degeneracies or approach the Grassmann cut locus relative to
$[\mathbf U_0]$, making the shortest reference less stable numerically.
This is why $\alpha$ is a shared method hyperparameter rather than an
example-specific quantity fitted to maximize each score.

A standard perturbation statement makes the intermediate regime
precise.  Let
$\mathbf A=\mathbf H_L^\top\mathbf H_L$ and
$\mathbf A^+=(\mathbf H_L^+)^\top\mathbf H_L^+$, and suppose the
$r$th and $(r+1)$st eigenvalues of $\mathbf A$ are separated by a
positive gap $g$.  Whenever
$\|\mathbf A^+-\mathbf A\|_2<g$, a Davis--Kahan bound gives, up to the
usual gap convention,
\[
 \|\sin\boldsymbol\Theta([\mathbf U_L],Y)\|_2
 \leq
 C\frac{\|\mathbf A^+-\mathbf A\|_2}{g},
\]
for the constant $C$ associated with the chosen gap convention.
Thus, a small state correction produces a controlled target-subspace
change when the response covariance has a stable rank-$r$ spectral
gap.  This observation also explains why a repeated singular value at
the truncation boundary is an intrinsically sensitive case.

\subsection{Why the Target Is an Endpoint Rather Than a Full Path}

The gold response supplies a well-defined correction at the output
interface because the output head maps final states to token
probabilities.  It does not provide supervised hidden states at earlier
layers.  Replicating the final correction at every layer, interpolating
hidden matrices in ambient Euclidean coordinates, or training auxiliary
layerwise probes would each introduce an additional, noncanonical
assumption.  LAGD instead uses the target only as a boundary condition
and fills the missing intermediate supervision with the shortest
Grassmann geodesic.  The resulting path is determined by the initial
subspace, the label-anchored endpoint, and the canonical metric; the
next section gives the corresponding matrix formulas.

\section{Grassmann Geometry in Computable Form}
\label{app:grassmann-computation}

This section translates the intrinsic notation in the main paper into
small matrix operations.  The formulas are stated for the canonical
Grassmann metric and can be implemented without constructing any
$d\times d$ dense matrix.

\subsection{Horizontal Tangent Representation}

Choose an orthonormal basis
$\mathbf U\in\lagdSt(d,r)$ for a point $[\mathbf U]$.  A tangent vector
at that Grassmann point can be represented by a horizontal matrix
\[
 T_{[\mathbf U]}\lagdGr(r,d)
 \cong
 \{\boldsymbol\Xi\in\mathbb R^{d\times r}:
 \mathbf U^\top\boldsymbol\Xi=\mathbf 0\}.
\]
The canonical tangent inner product is
$\langle\boldsymbol\Xi,\boldsymbol\eta\rangle_F
=\operatorname{tr}(\boldsymbol\Xi^\top\boldsymbol\eta)$.
Although a different basis $\mathbf U\mathbf Q$ uses correspondingly
rotated matrix coordinates, tangent norms, inner products, geodesic
distances, and the final score are independent of this gauge.

For two points represented by $\mathbf U,\mathbf V\in\lagdSt(d,r)$,
compute
\[
 \mathbf U^\top\mathbf V
 =
 \mathbf Q_U
 \operatorname{Diag}(\cos\vartheta_1,\ldots,\cos\vartheta_r)
 \mathbf Q_V^\top .
\]
The principal angles are chosen in $[0,\pi/2]$, and
\[
 d_{\rm Gr}^2([\mathbf U],[\mathbf V])
 =
 \sum_{j=1}^r\vartheta_j^2 .
\]
Only an $r\times r$ singular value decomposition is required after the
two bases have been formed.

\subsection{Logarithm Map}
\label{app:grassmann-log}

Assume first that $\mathbf U^\top\mathbf V$ is nonsingular, equivalently
that every principal angle is strictly below $\pi/2$.  Form
\[
 \mathbf M
 =
 (\mathbf I-\mathbf U\mathbf U^\top)
 \mathbf V(\mathbf U^\top\mathbf V)^{-1}.
\]
The projector need not be materialized; one evaluates
$\mathbf V-\mathbf U(\mathbf U^\top\mathbf V)$ instead.  Let the thin SVD
be
\[
 \mathbf M
 =
 \mathbf A\,\tan(\boldsymbol\Theta)\,\mathbf B^\top,
\]
where $\mathbf A^\top\mathbf A=\mathbf I$,
$\mathbf B^\top\mathbf B=\mathbf I$, and the diagonal entries of
$\boldsymbol\Theta$ lie in $[0,\pi/2)$.  A horizontal lift of the
Grassmann logarithm is
\[
 \lagdLog_{\mathbf U}([\mathbf V])
 =
 \mathbf A\boldsymbol\Theta\mathbf B^\top .
\]
It satisfies
\[
 \mathbf U^\top\lagdLog_{\mathbf U}([\mathbf V])=\mathbf 0,
 \qquad
 \|\lagdLog_{\mathbf U}([\mathbf V])\|_F
 =d_{\rm Gr}([\mathbf U],[\mathbf V]).
\]

Directly inverting $\mathbf U^\top\mathbf V$ is unnecessary and
undesirable.  A stable implementation solves a linear system or uses a
cosine--sine decomposition.  Near a principal angle of $\pi/2$, the
shortest logarithm approaches the cut locus and becomes ill conditioned.
The implementation should detect this condition by the smallest
singular value of $\mathbf U^\top\mathbf V$, rather than silently
amplifying roundoff.

\subsection{Exponential Map and the Reference Geodesic}

Let a horizontal tangent have thin SVD
\[
 \boldsymbol\Xi
 =
 \mathbf A\boldsymbol\Theta\mathbf B^\top,
 \qquad
 p=\operatorname{rank}(\boldsymbol\Xi)\leq r,
\]
with $\mathbf A\in\mathbb R^{d\times p}$,
$\mathbf B\in\mathbb R^{r\times p}$, and diagonal
$\boldsymbol\Theta\in\mathbb R^{p\times p}$.  An orthonormal basis along
the geodesic is
\[
\begin{split}
 \mathbf U(t)
 ={}&
 \big[
 \mathbf U\mathbf B\cos(t\boldsymbol\Theta)
 +\mathbf A\sin(t\boldsymbol\Theta)
 \big]\mathbf B^\top\\
 &+\mathbf U(\mathbf I-\mathbf B\mathbf B^\top).
\end{split}
\]
Therefore,
\[
 \lagdExp_{[\mathbf U]}(t\boldsymbol\Xi)
 =
 [\mathbf U(t)].
\]
The columns of $\mathbf U(t)$ remain orthonormal because the two
rotating blocks are mutually orthogonal.

For LAGD, take
\[
 \boldsymbol\Delta
 =
 \lagdLog_{\mathbf U_0}(Y)
 =
 \mathbf A\boldsymbol\Theta\mathbf B^\top.
\]
Then the sampled reference is simply
\[
 G_i^Y=[\mathbf U(s_i)],
 \qquad s_i=i/L.
\]
When the largest principal angle between $[\mathbf U_0]$ and $Y$ is
strictly smaller than $\pi/2$, this is the unique shortest geodesic.
Its constant speed is
\[
 \|\dot\gamma_Y(s)\|
 =
 \|\boldsymbol\Theta\|_F
 =
 d_{\rm Gr}([\mathbf U_0],Y),
\]
and its energy on $[0,1]$ is
$d_{\rm Gr}^2([\mathbf U_0],Y)$.  Hence the reference is the
minimum-energy interpolation of the two supervised boundary states
under the canonical metric.

\subsection{Parallel Transport Along the Reference}
\label{app:parallel-transport}

Residuals
$\mathbf R_i=\lagdLog_{G_i^Y}([\mathbf U_i])$
belong to different tangent spaces and cannot be added or detrended
before alignment.  LAGD transports every residual along the same
reference geodesic, which fixes the otherwise path-dependent comparison.

For the reference factorization above, define
\[
 \mathbf A(t)
 =
 -\mathbf U_0\mathbf B\sin(t\boldsymbol\Theta)
 +\mathbf A\cos(t\boldsymbol\Theta).
\]
The columns of $\mathbf A(t)$ are orthonormal and horizontal at
$[\mathbf U(t)]$.  If
$\boldsymbol\Xi\in T_{[\mathbf U_0]}\lagdGr(r,d)$, its forward parallel
transport to $[\mathbf U(t)]$ is
\[
 {\cal T}_{0\rightarrow t}(\boldsymbol\Xi)
 =
 \mathbf A(t)\mathbf A^\top\boldsymbol\Xi
 +(\mathbf I-\mathbf A\mathbf A^\top)\boldsymbol\Xi .
\]
This expression rotates the component in the geodesic normal plane and
leaves the orthogonal component fixed.  It preserves the Frobenius
inner product and produces a horizontal tangent at $\mathbf U(t)$.

The inverse operation used by LAGD is
\[
 {\cal T}_{t\rightarrow 0}(\boldsymbol\eta)
 =
 \mathbf A\mathbf A(t)^\top\boldsymbol\eta
 +(\mathbf I-\mathbf A(t)\mathbf A(t)^\top)\boldsymbol\eta ,
\]
for
$\boldsymbol\eta\in T_{[\mathbf U(t)]}\lagdGr(r,d)$.  Thus, in a
consistent choice of geodesic bases,
\[
 \mathbf Z_i
 =
 {\cal T}_{s_i\rightarrow 0}(\mathbf R_i).
\]
Again, neither displayed identity matrix is formed: for example,
$(\mathbf I-\mathbf A\mathbf A^\top)\boldsymbol\Xi
=\boldsymbol\Xi-\mathbf A(\mathbf A^\top\boldsymbol\Xi)$.

Because parallel transport is an isometry,
\[
 \|\mathbf Z_i\|_F=\|\mathbf R_i\|_F
 =d_{\rm Gr}(G_i^Y,[\mathbf U_i]).
\]
In particular,
\[
 \|\mathbf Z_L\|_F^2
 =
 d_{\rm Gr}^2(Y,[\mathbf U_L]),
\]
which proves the equality between the transported endpoint norm and the
intrinsic endpoint distance used in the main paper.

\subsection{Gauge Independence of the Computation}

SVD routines may return different signs or orthogonal bases for a
repeated singular subspace.  Such differences must not be interpreted
as different geometric trajectories.  Each operation above descends to
the quotient:

\begin{enumerate}
\item $\mathbf U^\top\mathbf V$ changes by left and right orthogonal
factors when either basis is rotated, so its singular values and
principal angles are unchanged.
\item The logarithm and exponential transform equivariantly under a
basis rotation at the base point.  They represent the same tangent
vector and endpoint on the quotient.
\item Parallel transport preserves the quotient tangent inner product.
After all residuals are expressed in one gauge at $[\mathbf U_0]$, a
change of that gauge right-multiplies every tangent matrix by the same
orthogonal factor.
\item Frobenius norms of $\mathbf Z_L$ and of every modal coefficient
$\mathbf C_k$ are invariant to that common factor.
\end{enumerate}

It follows that both LAGD energy components are properties of the
subspace trajectory, not of arbitrary SVD signs.

\subsection{Numerical Safeguards}
\label{app:numerical-safeguards}

A robust implementation should apply the following safeguards
consistently to every candidate.

\paragraph{Orthonormalization.}
Re-orthonormalize extracted bases with a thin QR or polar factor before
using Grassmann operations.  Check
$\|\mathbf U_i^\top\mathbf U_i-\mathbf I\|_F$ against a fixed tolerance.

\paragraph{Angle clipping.}
Roundoff can place a singular value of
$\mathbf U^\top\mathbf V$ just outside $[0,1]$.  Clip only to this
mathematically valid interval before evaluating $\arccos$.  This is a
numerical correction, not a tunable change to the score.

\paragraph{Cut-locus detection.}
If the smallest singular value of
$\mathbf U^\top\mathbf V$ falls below a declared tolerance, flag the
logarithm as near-cut-locus.  Possible predeclared policies are to use a
stable CS-based logarithm, reject the candidate as numerically
undefined, or regularize all candidates by the same rule.  Choosing a
different branch opportunistically per example would compromise
reproducibility.

\paragraph{Precision.}
Hidden-state collection can follow the model precision, but the
$r\times r$ factorizations, principal angles, modal accumulation, and
candidate-set standardization are inexpensive enough to perform in
FP32 or FP64.  This avoids losing small angular differences when the
model itself runs in a lower-precision format.

\paragraph{Path convention.}
Transport must be along $\gamma_Y$ in the direction
$G_i^Y\rightarrow[\mathbf U_0]$.  Transporting along an independently
chosen shortest path from each observed point, or comparing raw tangent
matrices without transport, defines a different method because
Grassmann tangent spaces at distinct points are not canonically
identical.

\section{Proofs and Further Properties of the Decomposition}
\label{app:theory-proofs}

Throughout this section,
$E=T_{[\mathbf U_0]}\lagdGr(r,d)$ is equipped with the Frobenius inner
product.  All identities therefore apply coordinatewise to tangent
matrices; no choice of a vectorization convention is required.

\subsection{Discrete Variation Equals Piecewise-Linear Sobolev Variation}

Let $\mathbf X=(\mathbf X_0,\ldots,\mathbf X_L)\in E^{L+1}$ and let
$\bar{\mathbf X}:[0,1]\to E$ be its continuous piecewise-linear
interpolant.  On the open interval $(s_{i-1},s_i)$,
\[
 \bar{\mathbf X}'(s)
 =
 \frac{\mathbf X_i-\mathbf X_{i-1}}{\Delta s}.
\]
The derivative is piecewise constant, and hence
\[
\begin{split}
 \int_0^1\|\bar{\mathbf X}'(s)\|_F^2\,ds
 &=
 \sum_{i=1}^{L}
 \int_{s_{i-1}}^{s_i}
 \left\|
 \frac{\mathbf X_i-\mathbf X_{i-1}}{\Delta s}
 \right\|_F^2 ds\\
 &=
 \Delta s\sum_{i=1}^{L}
 \left\|
 \frac{\mathbf X_i-\mathbf X_{i-1}}{\Delta s}
 \right\|_F^2\\
 &=V(\mathbf X).
\end{split}
\]
Thus, the notation
$\|\bar{\mathbf X}\|_{H^1(0,1;E)}^2$ in the main text refers to the
first-order homogeneous Sobolev seminorm.  It measures variation, not
the full inhomogeneous norm that would additionally include
$\int_0^1\|\bar{\mathbf X}(s)\|_F^2ds$.

\subsection{Complete Proof of Proposition 1}
\label{app:proof-one}

Recall
\[
 \mathbf e=\mathbf Z_L,\qquad
 \mathbf b_i=s_i\mathbf e,\qquad
 \mathbf q_i=\mathbf Z_i-\mathbf b_i,
\]
with $\mathbf Z_0=\mathbf 0$ and
$\mathbf q_0=\mathbf q_L=\mathbf 0$.  Since
\[
 \frac{\mathbf b_i-\mathbf b_{i-1}}{\Delta s}
 =\mathbf e,
\]
the discrete derivative of $\mathbf Z=\mathbf b+\mathbf q$ is
\[
 \frac{\mathbf Z_i-\mathbf Z_{i-1}}{\Delta s}
 =
 \mathbf e+
 \frac{\mathbf q_i-\mathbf q_{i-1}}{\Delta s}.
\]
Expanding the squared norm and summing gives
\[
\begin{split}
 V(\mathbf Z)
 ={}&
 \Delta s\sum_{i=1}^L\|\mathbf e\|_F^2
 +V(\mathbf q)\\
 &+
 2\sum_{i=1}^L
 \left\langle
 \mathbf e,\mathbf q_i-\mathbf q_{i-1}
 \right\rangle_F .
\end{split}
\]
The first term equals $\|\mathbf e\|_F^2$ because
$L\Delta s=1$.  The cross term telescopes:
\[
 \sum_{i=1}^L(\mathbf q_i-\mathbf q_{i-1})
 =
 \mathbf q_L-\mathbf q_0
 =
 \mathbf 0.
\]
Therefore,
\[
 V(\mathbf Z)
 =
 \|\mathbf Z_L\|_F^2+V(\mathbf q)
 =
 \lagdEnd+V(\mathbf q).
\]

It remains to prove the minimum-variation statement.  Let
$\mathbf X$ be any sequence satisfying
$\mathbf X_0=\mathbf 0$ and $\mathbf X_L=\mathbf e$.  Write
$\mathbf X=\mathbf b+\widetilde{\mathbf q}$, where
$\widetilde{\mathbf q}_0=\widetilde{\mathbf q}_L=\mathbf 0$.
Repeating the calculation above yields
\[
 V(\mathbf X)
 =
 \|\mathbf e\|_F^2+V(\widetilde{\mathbf q})
 \geq
 \|\mathbf e\|_F^2
 =
 V(\mathbf b).
\]
Equality requires
$V(\widetilde{\mathbf q})=0$, so every consecutive difference of
$\widetilde{\mathbf q}$ is zero.  The boundary values then force
$\widetilde{\mathbf q}_i=\mathbf 0$ for all $i$.  Hence
$\mathbf b_i=s_i\mathbf e$ is the unique minimizer.
\hfill$\square$

\paragraph{Interpretation.}
The identity is a Pythagorean decomposition in the discrete derivative
inner product.  The affine bridge is orthogonal to every zero-boundary
perturbation because the latter's derivative has zero discrete integral.
The endpoint term is therefore not an arbitrary penalty added to an
interior term: it is exactly the unavoidable amount of first-order
variation imposed by the transported terminal displacement.

\subsection{Continuous Counterpart}

The same argument holds in the Sobolev space
$H^1(0,1;E)$.  If $\mathbf z(0)=\mathbf 0$,
$\mathbf z(1)=\mathbf e$, and
$\mathbf q(s)=\mathbf z(s)-s\mathbf e$, then
$\mathbf q(0)=\mathbf q(1)=\mathbf 0$ and
\[
\begin{split}
 \int_0^1\|\mathbf z'(s)\|_F^2ds
 &=
 \int_0^1\|\mathbf e+\mathbf q'(s)\|_F^2ds\\
 &=
 \|\mathbf e\|_F^2
 +\int_0^1\|\mathbf q'(s)\|_F^2ds\\
 &\quad+
 2\langle\mathbf e,\mathbf q(1)-\mathbf q(0)\rangle_F\\
 &=
 \|\mathbf e\|_F^2+
 \int_0^1\|\mathbf q'(s)\|_F^2ds.
\end{split}
\]
This shows that the discrete construction is not an artifact of a
particular number of recorded layers; it is the exact grid analogue of
the standard endpoint--zero-boundary decomposition.

\subsection{Explicit Dirichlet Eigenpairs}
\label{app:dirichlet-eigenpairs}

For $k=1,\ldots,L-1$, define
\[
 \phi_k(i)
 =
 \begin{cases}
 \sqrt{2}\sin(\pi k i/L), & 1\leq i\leq L-1,\\
 0, & i\in\{0,L\}.
 \end{cases}
\]
The discrete sine orthogonality identity gives
\[
 \Delta s\sum_{i=1}^{L-1}\phi_k(i)\phi_\ell(i)
 =
 \delta_{k\ell}.
\]
Using
$2\sin a-\sin(a-b)-\sin(a+b)
=4\sin a\sin^2(b/2)$, one obtains
\[
\begin{aligned}
 \Delta_D\phi_k
 &=
 \lambda_k\phi_k,
 &\qquad
 \lambda_k
 &=
 \frac{4}{(\Delta s)^2}
 \sin^2\left(\frac{\pi k}{2L}\right)\\
 & & &=
 4L^2\sin^2\left(\frac{\pi k}{2L}\right).
\end{aligned}
\]
These eigenvalues are strictly increasing for
$k=1,\ldots,L-1$.  For fixed $k$ and a refined grid,
$\lambda_k\to\pi^2k^2$, matching the eigenvalues of the continuous
positive Dirichlet Laplacian on $[0,1]$.

Because the modes are an orthonormal basis in the depth coordinate,
every zero-boundary tangent sequence has the unique expansion
\[
 \mathbf q_i
 =
 \sum_{k=1}^{L-1}\phi_k(i)\mathbf C_k,
 \qquad
 \mathbf C_k
 =
 \Delta s\sum_{i=1}^{L-1}\phi_k(i)\mathbf q_i.
\]
Each coefficient $\mathbf C_k$ remains a tangent matrix in $E$.

\subsection{Discrete Integration by Parts}

For zero-boundary sequences $\mathbf A,\mathbf B\in\mathcal H_0$,
expanding the stencil and shifting indices gives
\[
\begin{split}
 \lagdInner{\mathbf A}{\Delta_D\mathbf B}
 &=
 \frac{1}{\Delta s}
 \sum_{i=1}^{L}
 \left\langle
 \mathbf A_i-\mathbf A_{i-1},
 \mathbf B_i-\mathbf B_{i-1}
 \right\rangle_F .
\end{split}
\]
No boundary term remains because
$\mathbf A_0=\mathbf A_L=\mathbf B_0=\mathbf B_L=\mathbf 0$.
Setting $\mathbf A=\mathbf B=\mathbf q$ yields
\[
 \lagdInner{\mathbf q}{\Delta_D\mathbf q}
 =
 \Delta s\sum_{i=1}^L
 \left\|
 \frac{\mathbf q_i-\mathbf q_{i-1}}{\Delta s}
 \right\|_F^2
 =
 V(\mathbf q).
\]
This also proves that $\Delta_D$ is self-adjoint and positive definite
on $\mathcal H_0$.

\subsection{Complete Proof of Proposition 2}
\label{app:proof-two}

Insert the modal expansion into the quadratic form:
\[
\begin{split}
 V(\mathbf q)
 &=
 \lagdInner{\mathbf q}{\Delta_D\mathbf q}\\
 &=
 \left\langle
 \sum_k\phi_k\mathbf C_k,\,
 \sum_\ell\lambda_\ell\phi_\ell\mathbf C_\ell
 \right\rangle_{\Delta s}\\
 &=
 \sum_{k=1}^{L-1}
 \lambda_k\|\mathbf C_k\|_F^2,
\end{split}
\]
where the cross terms vanish by sine-mode orthonormality.  This proves
the first identity.

For the second identity, $P_K$ preserves the first $K$ modes and removes
the rest.  Spectral functional calculus gives
\[
 (\epsilon\mathbf I+\Delta_D)^{-1/2}P_K\mathbf q
 =
 \sum_{k=1}^K
 \frac{\phi_k\mathbf C_k}{\sqrt{\epsilon+\lambda_k}}.
\]
Taking its squared weighted norm and using orthonormality once more
gives
\[
 \left\|
 (\epsilon\mathbf I+\Delta_D)^{-1/2}P_K\mathbf q
 \right\|_{\Delta s}^2
 =
 \sum_{k=1}^K
 \frac{\|\mathbf C_k\|_F^2}{\epsilon+\lambda_k}
 =
 \lagdBend.
\]
\hfill$\square$

\subsection{Equivalent Resolvent and Variational Forms}

Let
$\mathbf u=(\epsilon\mathbf I+\Delta_D)^{-1}P_K\mathbf q$.
Then
\[
 \lagdBend
 =
 \lagdInner{P_K\mathbf q}{\mathbf u}
 =
 \epsilon\|\mathbf u\|_{\Delta s}^2+V(\mathbf u).
\]
Equivalently,
\[
 \lagdBend
 =
 \max_{\mathbf v\in\operatorname{range}(P_K)}
 \left\{
 2\lagdInner{\mathbf q}{\mathbf v}
 -\epsilon\|\mathbf v\|_{\Delta s}^2
 -V(\mathbf v)
 \right\},
\]
with maximizer $\mathbf v=\mathbf u$.  This form shows that the score is
large when the detrended residual correlates with a low-variation test
trajectory.  Rapidly oscillating test trajectories are penalized by
$V(\mathbf v)$, which formalizes the intended preference for coherent
depth-wise structure.

\subsection{Spectral Bounds and Truncation Error}
\label{app:spectral-bounds}

Parseval's identity and the spectral formula give
\[
 \|\mathbf q\|_{\Delta s}^2
 =
 \sum_{k=1}^{L-1}\|\mathbf C_k\|_F^2,
 \qquad
 V(\mathbf q)
 =
 \sum_{k=1}^{L-1}\lambda_k\|\mathbf C_k\|_F^2.
\]
The discrete Poincare inequality follows immediately:
\[
 \|\mathbf q\|_{\Delta s}^2
 \leq
 \frac{V(\mathbf q)}{\lambda_1}.
\]
For the retained modes,
\[
 \frac{\|P_K\mathbf q\|_{\Delta s}^2}
 {\epsilon+\lambda_K}
 \leq
 \lagdBend
 \leq
 \frac{\|P_K\mathbf q\|_{\Delta s}^2}
 {\epsilon+\lambda_1}.
\]
The energy can also be bounded by projected first-order variation:
\[
 \frac{V(P_K\mathbf q)}
 {\lambda_K(\epsilon+\lambda_K)}
 \leq
 \lagdBend
 \leq
 \frac{V(P_K\mathbf q)}
 {\lambda_1(\epsilon+\lambda_1)}.
\]

To quantify the effect of truncation, define the untruncated regularized
energy
\[
 E_{\rm full}^{(-1)}
 =
 \sum_{k=1}^{L-1}
 \frac{\|\mathbf C_k\|_F^2}{\epsilon+\lambda_k}.
\]
Then
\[
\begin{split}
 0\leq E_{\rm full}^{(-1)}-\lagdBend
 &=
 \sum_{k=K+1}^{L-1}
 \frac{\|\mathbf C_k\|_F^2}{\epsilon+\lambda_k}\\
 &\leq
 \frac{\|(I-P_K)\mathbf q\|_{\Delta s}^2}
 {\epsilon+\lambda_{K+1}}\\
 &\leq
 \frac{V(\mathbf q)}
 {\lambda_{K+1}(\epsilon+\lambda_{K+1})}.
\end{split}
\]
The last bound decays as the first omitted eigenvalue grows.  It does
not assert that discarded modes are measurement noise; rather, it
states precisely how much they could contribute to the corresponding
full regularized energy.

\subsection{Canonical Residual Patterns}
\label{app:canonical-patterns}

Three patterns clarify the separation of the two score components.

\paragraph{Pure endpoint displacement.}
If $\mathbf Z_i=s_i\mathbf e$, then
$\mathbf q_i=\mathbf 0$ for all $i$, so
\[
 \lagdEnd=\|\mathbf e\|_F^2,
 \qquad
 \lagdBend=0.
\]
The observed discrepancy is entirely explained by the minimum-variation
bridge to the terminal mismatch.

\paragraph{Pure interior detour.}
If $\mathbf Z_L=\mathbf 0$ but an interior residual is nonzero, then
$\mathbf q=\mathbf Z$ and
\[
 \lagdEnd=0,
 \qquad
 \lagdBend>0
\]
whenever the residual has a nonzero coefficient among the first $K$
modes.  Thus, matching the target at the final layer does not erase a
coherent intermediate detour.

\paragraph{Single depth mode.}
For $\mathbf q_i=\phi_j(i)\mathbf A$,
\[
 V(\mathbf q)=\lambda_j\|\mathbf A\|_F^2,
\]
while
\[
 \lagdBend
 =
 \begin{cases}
 \|\mathbf A\|_F^2/(\epsilon+\lambda_j), & j\leq K,\\
 0, & j>K.
 \end{cases}
\]
At equal coefficient norm, a lower-frequency mode contributes more to
$\lagdBend$, even though it contributes less to first-order variation.
This contrast is intentional: $V$ measures roughness, whereas
$\lagdBend$ measures persistent, smoothly distributed residual
structure.

\subsection{Perturbation Stability in the Common Frame}

Consider two aligned residual sequences $\mathbf Z$ and
$\mathbf Z'$, and set
$\mathbf D_i=\mathbf Z_i-\mathbf Z_i'$.  Their detrended difference is
\[
 \mathbf q_i-\mathbf q_i'
 =
 \mathbf D_i-s_i\mathbf D_L.
\]
With
\[
 c_s
 =
 \Delta s\sum_{i=1}^{L-1}s_i^2
 =
 \frac{(L-1)(2L-1)}{6L^2}
 <\frac13,
\]
the elementary inequality
$\|\mathbf a-\mathbf b\|^2\leq
2\|\mathbf a\|^2+2\|\mathbf b\|^2$ gives
\[
 \|\mathbf q-\mathbf q'\|_{\Delta s}^2
 \leq
 2\Delta s\sum_{i=1}^{L-1}\|\mathbf D_i\|_F^2
 +2c_s\|\mathbf D_L\|_F^2.
\]

Let
$\mathbf A_K=P_K(\epsilon\mathbf I+\Delta_D)^{-1}P_K$.
Its operator norm is $(\epsilon+\lambda_1)^{-1}$.  Since
$\lagdBend(\mathbf q)=\lagdInner{\mathbf q}{\mathbf A_K\mathbf q}$,
\[
\begin{aligned}
 |\lagdBend(\mathbf q)-\lagdBend(\mathbf q')|
 &\leq
 \frac{\|\mathbf q-\mathbf q'\|_{\Delta s}}
 {\epsilon+\lambda_1}\\
 &\quad\times
 \big(\|\mathbf q\|_{\Delta s}+\|\mathbf q'\|_{\Delta s}\big).
\end{aligned}
\]
Similarly,
\[
 \left|
 \|\mathbf Z_L\|_F^2-\|\mathbf Z_L'\|_F^2
 \right|
 \leq
 \|\mathbf D_L\|_F
 \big(\|\mathbf Z_L\|_F+\|\mathbf Z_L'\|_F\big).
\]
These bounds show continuity of both raw energies once the logarithms
and transports remain in a regular neighborhood away from the cut
locus.  They do not remove the separate sensitivity of the subspace
extraction when a singular-value gap collapses, discussed in
Section~\ref{app:alpha-role}.

\subsection{What the Bending Term Is and Is Not}

The word ``bending'' describes a coherent deviation of the observed
trajectory from the label-anchored reference after the terminal trend
has been removed.  The score is not the intrinsic geodesic curvature of
the observed Grassmann curve.  Computing geodesic curvature would
require covariant derivatives of an observed velocity and would
emphasize local second-order changes.  LAGD instead logs observed points
against one reference, transports the residuals to a common tangent
space, removes the affine boundary component, and measures the
low-frequency residual amplitude with a regularized inverse-Laplacian
metric.  This construction is both more stable on a sparse layer grid
and directly tied to the endpoint--interior decomposition proved above.

\section{Calibration, Invariances, and Score Semantics}
\label{app:score-properties}

\subsection{Explicit Candidate-Set Standardization}

For a component $a\in\{\mathrm{end},\mathrm{bend}\}$ and candidate
$c\in\mathcal C$, define
\[
 u_a(c)=\log(E_a(c)+\delta).
\]
For $n=|\mathcal C|$, a concrete population-standardization convention
is
\[
 \mu_a=\frac1n\sum_{c\in\mathcal C}u_a(c),
 \qquad
 \sigma_a=
 \left[
 \frac1n\sum_{c\in\mathcal C}(u_a(c)-\mu_a)^2
 \right]^{1/2},
\]
and
\[
 \widetilde E_a(c)
 =
 \begin{cases}
 (u_a(c)-\mu_a)/\sigma_a, & \sigma_a>0,\\
 0, & \sigma_a=0.
 \end{cases}
\]
The final score is
\[
 S_{\boldsymbol\theta,\mathcal C}(c)
 =
 \widetilde E_{\rm end}(c)+
 \widetilde E_{\rm bend}(c).
\]
Using the sample standard deviation instead multiplies both standardized
components by the same positive factor
$\sqrt{(n-1)/n}$ and therefore leaves the final ranking unchanged,
provided the same convention is used for both components.

The log transform and standardization serve different roles.  The log
is order preserving and turns multiplicative gaps into additive gaps:
\[
 \log(E_1+\delta)-\log(E_2+\delta)
 =
 \log\frac{E_1+\delta}{E_2+\delta}.
\]
Standardization then removes the location and dispersion of each
component within the current pool.  Hence a unit contribution means one
candidate-set standard deviation of log energy, regardless of whether
it came from endpoint or interior geometry.

\subsection{Ordering and Pool Dependence}

Whenever $\sigma_a>0$, the map
$E_a(c)\mapsto\widetilde E_a(c)$ is strictly increasing if the
statistics of the already formed candidate set are viewed jointly.
Thus, componentwise standardization does not change the ordering
induced by $\lagdEnd$ or $\lagdBend$ separately.  It changes the scale on
which the two orderings are combined.

The combined score is intrinsically candidate-set relative.  Two
consequences are worth making explicit.

\begin{enumerate}
\item A value such as $S=2$ is not an absolute measure of training
utility and should not be compared across online rounds without
retaining the corresponding calibration statistics.
\item Adding or removing candidates can change every standardized
score, even though each candidate's two raw geometric energies remain
unchanged.  This behavior is expected for a selector whose task is to
allocate a fixed budget within the current group.
\end{enumerate}

If one raw component is constant across the candidate group, it carries
no ranking information and contributes zero by definition.  This policy
also prevents division by a numerically zero standard deviation.
Implementations should use a declared variance tolerance and report how
often it is triggered.

\subsection{Effect of Multiplicative Units}

Suppose all values of one energy component and its stabilizer are
rescaled by a common $\kappa>0$:
\[
 E_a'(c)=\kappa E_a(c),
 \qquad
 \delta'=\kappa\delta.
\]
Then
\[
 \log(E_a'(c)+\delta')
 =
 \log\kappa+\log(E_a(c)+\delta),
\]
so candidate-set standardization removes the common additive shift and
the component is exactly unchanged.  If $\delta$ is held fixed while
only the energy is rescaled, exact invariance no longer holds near the
stabilizer floor.  It is recovered asymptotically for
$E_a(c)\gg\delta$.  This distinction is why $\delta$ should be treated
as part of the numerical definition of an energy, not as an unrelated
postprocessing constant.

\subsection{Finite-Pool Outlier Bound}

Population-standardized values satisfy
\[
 \sum_{c\in\mathcal C}\widetilde E_a(c)=0,
 \qquad
 \sum_{c\in\mathcal C}\widetilde E_a(c)^2=n
\]
when $\sigma_a>0$.  These two identities imply
\[
 |\widetilde E_a(c)|\leq\sqrt{n-1}.
\]
To see this, fix one value $z$; the remaining $n-1$ values sum to
$-z$, so Cauchy--Schwarz gives a remaining squared sum of at least
$z^2/(n-1)$.  Since the total squared sum is $n$,
$z^2+z^2/(n-1)\leq n$, or $z^2\leq n-1$.
This bound does not eliminate sensitivity to outliers, but it prevents
an unbounded raw energy from contributing an unbounded standardized
value in a fixed finite group.

\subsection{Intrinsic and Coordinate Invariances}

\paragraph{Independent basis rotations.}
At each layer, replace
$\mathbf U_i$ by $\mathbf U_i\mathbf Q_i$ for arbitrary
$\mathbf Q_i\in O(r)$, and choose any orthonormal basis for $Y$.  These
matrices represent the same Grassmann points.  Since the logarithm,
geodesic, transport, and distance are quotient operations, the tangent
coordinates may rotate but
\[
 \|\mathbf Z_L\|_F
 \quad\text{and}\quad
 \|\mathbf C_k\|_F
\]
remain unchanged.  Therefore, both raw energies and the calibrated
score are basis invariant.

\paragraph{Global orthogonal feature coordinates.}
Let $\mathbf O\in O(d)$ and transform every hidden column vector and the
output head by
\[
 \mathbf h'=\mathbf O\mathbf h,
 \qquad
 \mathbf W_{\rm out}'=\mathbf W_{\rm out}\mathbf O^\top.
\]
Logits are unchanged.  Moreover,
\[
\begin{split}
 (\mathbf h')^+
 &=
 \mathbf O\mathbf h
 -\alpha(\mathbf W_{\rm out}\mathbf O^\top)^\top
 (\mathbf p-\mathbf e_y)\\
 &=
 \mathbf O
 \left[
 \mathbf h-\alpha\mathbf W_{\rm out}^\top
 (\mathbf p-\mathbf e_y)
 \right]
 =
 \mathbf O\mathbf h^+.
\end{split}
\]
Every observed and target subspace is mapped by the same Grassmann
isometry $[\mathbf U]\mapsto[\mathbf O\mathbf U]$.  Principal angles,
transported tangent norms, modal norms, and the LAGD score are therefore
unchanged.  This is stronger than invariance to an SVD sign: it shows
that the score does not depend on an arbitrary orthogonal coordinate
system for the hidden space.

\paragraph{Common state translation before centering.}
As shown in Lemma 1, adding one common vector to every response state at
a given layer leaves that layer's centered observed subspace unchanged.
This is not a claim of invariance to an arbitrary translation of the
entire neural network: logits and label corrections would generally
change unless the output mapping were adjusted consistently.

\paragraph{Response-token permutation.}
Permuting response rows preserves the centered covariance and therefore
the subspace at a fixed layer.  LAGD consequently describes how the
response-state cloud evolves across depth, not how token positions are
ordered inside that cloud.

\subsection{Why the Two Components Are Complementary}

The endpoint--interior identity proves
\[
 V(\mathbf Z)=\lagdEnd+V(\mathbf q),
\]
but the implemented interior score is a low-frequency negative-order
energy rather than the full $V(\mathbf q)$.  The two final components
therefore answer different questions:

\begin{itemize}
\item $\lagdEnd$ asks how far the final response subspace remains from
the local gold-directed endpoint.
\item $\lagdBend$ asks how much of the detrended discrepancy persists in
smooth depth modes, including cases where the final subspace reaches
the target.
\end{itemize}

The canonical patterns in Section~\ref{app:canonical-patterns} show that
neither component determines the other.  Candidate-set standardization
then assigns them equal units before addition.  The score contains no
learned mixing coefficient, which avoids fitting an extra weighting
model but encodes the design choice that one standardized endpoint
deviation and one standardized bending deviation have equal marginal
weight.

\subsection{Ties and Deterministic Top-\texorpdfstring{$B$}{B} Selection}

The mathematical rule $\operatorname{TopB}$ is set-valued when candidates
tie at the budget boundary.  A reproducible implementation should use a
fixed secondary key, such as the immutable index of an example in the
candidate stream.  The same key must be used by every baseline that can
tie.  Random tie breaking is also valid if its random generator and seed
are logged, but it introduces another source of variation that should
not be conflated with training-seed variation.

\subsection{Relationship to Training Utility}

The theoretical results establish properties of the score construction:
the target is locally label-directed, the reference is a shortest
geodesic, detrending is the unique minimum-variation boundary removal,
and the bending term has an exact truncated $H^{-1}$ interpretation.
They do not prove that a larger score always yields a larger decrease in
future validation loss.  Such a statement would require assumptions
linking representation geometry, the optimizer, interactions among
selected examples, and the downstream distribution.  In this paper,
the connection to training utility is tested empirically by downstream
performance, response-length controls, and component ablations.  This
separation keeps the geometric guarantees and the empirical utility
claim logically distinct.

\section{Implementation and Reproducibility}
\label{app:implementation}

This section records the implementation choices that are necessary to
reproduce LAGD.  Lower-level engineering details and executable tests are
provided with the released code.

\subsection{Scoring and Selection}

\begin{algorithm*}[!t]
\caption{LAGD selection for one candidate group}
\label{alg:lagd-implementation}
\small
\begin{algorithmic}[1]
\renewcommand{\algorithmicrequire}{\textbf{Input:}}
\renewcommand{\algorithmicensure}{\textbf{Output:}}
\REQUIRE Current model $f_{\boldsymbol\theta}$; candidate group
$\mathcal C$; layer grid; $r,\alpha,K,\epsilon,\delta$; budget $B$
\ENSURE Selected set $\mathcal S$
\FORALL{$c=(x,y)\in\mathcal C$}
  \STATE Collect response states
  $\{\mathbf X_i\}_{i=0}^{L}$ and final logits in inference mode
  \FOR{$i=0,\ldots,L$}
    \STATE $\mathbf U_i\leftarrow
    \lagdTopSub_r(\lagdCenter(\mathbf X_i))$
  \ENDFOR
  \STATE $\mathbf G_h\leftarrow
  (\mathbf P-\mathbf Y_{\rm onehot})\mathbf W_{\rm out}$
  \STATE $\mathbf U_Y\leftarrow
  \lagdTopSub_r(\lagdCenter(\mathbf X_L-\alpha\mathbf G_h))$
  \STATE $\boldsymbol\Delta\leftarrow
  \lagdLog_{\mathbf U_0}([\mathbf U_Y])$
  \FOR{$i=0,\ldots,L$}
    \STATE $\mathbf U_G(i)\leftarrow
    \lagdExp_{\mathbf U_0}(s_i\boldsymbol\Delta)$
    \STATE $\mathbf Z_i\leftarrow
    \lagdPT^{\gamma_Y}_{s_i\rightarrow0}
    (\lagdLog_{\mathbf U_G(i)}([\mathbf U_i]))$
    \STATE $\mathbf q_i\leftarrow\mathbf Z_i-s_i\mathbf Z_L$
  \ENDFOR
  \STATE $E_{\rm end}(c)\leftarrow\|\mathbf Z_L\|_F^2$
  \FOR{$k=1,\ldots,K$}
    \STATE $\mathbf C_k\leftarrow
    \Delta s\sum_{i=1}^{L-1}\phi_k(i)\mathbf q_i$
  \ENDFOR
  \STATE $E_{\rm bend}(c)\leftarrow
  \sum_{k=1}^{K}\|\mathbf C_k\|_F^2/(\epsilon+\lambda_k)$
\ENDFOR
\FORALL{$a\in\{\mathrm{end},\mathrm{bend}\}$}
  \STATE $\widetilde{\mathbf E}_a\leftarrow
  \operatorname{SafeZScore}
  ([\log(E_a(c)+\delta)]_{c\in\mathcal C})$
\ENDFOR
\STATE $S(c)\leftarrow\widetilde E_{\rm end}(c)+
\widetilde E_{\rm bend}(c)$
\STATE $\mathcal S\leftarrow\operatorname{TopB}_{c\in\mathcal C}S(c)$,
subject to any predeclared length-profile quotas
\RETURN $\mathcal S$
\end{algorithmic}
\end{algorithm*}

Let $0\leq\ell_0<\cdots<\ell_L$ be the recorded layers and
$s_i=i/L$ their normalized depths.  The main configuration records nine
depth-spanning layers, yielding nine Grassmann points and eight depth
intervals.  For each prompt--response candidate, LAGD uses only supervised
response positions.  If a target token has sequence index $p+1$, the hidden
state at index $p$ is used to predict it.

Algorithm~\ref{alg:lagd-implementation} summarizes the complete selector.
The current model is run in teacher-forced inference mode, without a
parameter-gradient tape.  After all candidates in the current group have
been scored, the two raw components are log-transformed and standardized
\emph{within that group}.  Consequently, final scores cannot be computed
independently using global stream-level statistics.

The label correction is evaluated for all response tokens as
\[
 \mathbf X_L^+
 =\mathbf X_L-
 \alpha(\mathbf P-\mathbf Y_{\rm onehot})\mathbf W_{\rm out}.
\]
This operation does not backpropagate through Transformer parameters, but
it does require one vocabulary-to-hidden output-head multiplication.  The
implementation may chunk this multiplication to reduce memory, provided
that it preserves the full-vocabulary softmax normalization.

\subsection{Online Selection Protocol}

The experimental stream contains 507 consecutive groups of 100 candidates.
At group $t$, the current model scores all 100 candidates, selects 10, and
trains on those selected examples before processing group $t+1$.  Model,
optimizer, and scheduler states carry across groups.  Thus, a faithful
implementation must neither score the full 50,700-example stream once with
the initial model nor standardize scores over the full stream.  Candidate
order is fixed in controlled comparisons.

\subsection{Response-Length Allocation}
\label{app:length-wrappers}

Unconstrained LAGD ranks the entire candidate group.  The length-controlled
variants retain the same score but allocate the ten available slots across
predeclared response-length strata, then rank examples within each stratum.
Random-LAGD copies unconstrained LAGD's realized per-group allocation and
samples uniformly within strata; Random-Long applies the corresponding
long-response allocation as a sensitivity control.

The strict Random-LAGD control uses response-length edges
\[
[16,32,64,96,128,160,192,224,256,320,384,448].
\]
The reported Llama LAGD-Long configuration uses edges
\[
[128,256,320,384,448]
\]
and target weights
\[
[48,551,1083,1491,1081,816].
\]
Normalized target weights and accumulated fractional quota debt determine
the allocation in each group.  If a stratum lacks enough candidates, its
unfilled slots are reassigned to available strata by the same fixed priority
rule.  This wrapper changes only allocation; it does not change raw LAGD
scores.

\subsection{Computational Cost}

Table~\ref{tab:selection-time-accounting} separates the two operations
that are easy to conflate in selection-time comparisons: backpropagation
through the Transformer stack and the output-head multiplication used to
form the LAGD label-corrected target.

\begin{table*}[!t]
\centering
\small
\begin{tabular}{@{}p{0.17\textwidth}p{0.23\textwidth}p{0.22\textwidth}p{0.28\textwidth}@{}}
\toprule
Method family & Transformer backpropagation during scoring
& Output-head multiplication & Remaining selection-stage computation \\
\midrule
Full training & None; no examples are discarded before training
& None & No separate scoring stage; the full stream is retained. \\
Random selection & None
& None & Uniform sampling within each candidate group. \\
Gradient-based selectors & Required for candidate-specific scores
& Method dependent & Gradient extraction and method-specific score reduction. \\
LAGD & None
& One batched vocabulary-to-hidden product for the label-corrected target
& Teacher-forced hidden-state collection, low-rank subspace extraction, and
Grassmann scoring. \\
\bottomrule
\end{tabular}
\caption{Schematic selection-time accounting.  The table separates
Transformer backpropagation from the final-head multiplication used by the
LAGD target.  Actual end-to-end time also includes training on the selected
examples, data movement, and evaluation.}
\label{tab:selection-time-accounting}
\end{table*}

For $Q=L+1$ recorded layers, $m$ supervised response tokens, hidden size
$d$, and subspace rank $r$, truncated subspace extraction costs roughly
$O(Qmdr)$, while the Grassmann operations act on $d\times r$ bases and cost
$O(Q(dr^2+r^3))$.  LAGD additionally performs the batched output-head
multiplication above, but it requires no candidate-specific Transformer
backward pass.  This distinction explains the runtime advantage over
gradient-based selectors measured in Section~\ref{app:runtime-audit}.

Peak memory does not grow with the full stream size.  Candidates can be
processed in inference minibatches, retaining only requested response
states, low-rank bases, and two raw energies per candidate.  Activations are
released between minibatches, and no autograd graph or parameter-gradient
tensors are stored during selection.

\clearpage
\onecolumn
\raggedbottom
\begingroup
\section{Experimental Details and Additional Results}
\label{app:experimental-audit}

\subsection{Experimental Setup}
\setlength{\intextsep}{13pt}

We evaluate LAGD with Qwen3-8B-Base and Llama-3.1-8B on a cleaned
Alpaca instruction-tuning dataset.  After tokenization and removal of
examples with fewer than five supervised response tokens, each model is
trained on a fixed ordered stream of 50,700 examples.  The stream is
partitioned into 507 groups of 100 candidates.  At each group, an online
selector retains 10 examples, giving 5,070 training examples in total
($10\%$ of the stream), whereas Full trains on all 50,700 examples.

All methods use LoRA fine-tuning.  Within each model, controlled
comparisons use the same candidate order, selection budget, LoRA
initialization, training configuration, and evaluation protocol.
Table~\ref{tab:experiment-config} lists the main settings used for LAGD.

\begin{table}[H]
\centering
\small
\setlength{\tabcolsep}{6pt}
\renewcommand{\arraystretch}{1.30}
\begin{tabular}{p{0.28\textwidth}p{0.62\textwidth}}
\toprule
\textbf{Item} & \textbf{Setting} \\
\midrule
\multicolumn{2}{l}{\textbf{Data and online protocol}} \\
Candidate stream & 50,700 cleaned Alpaca examples \\
Stream organization & 507 ordered groups of 100 candidates \\
Selection budget & 10 examples per group; 5,070 examples in total \\
\addlinespace
\multicolumn{2}{l}{\textbf{Fine-tuning}} \\
Parameter-efficient tuning & LoRA, rank 16, scale 32 \\
LoRA dropout & 0.05 for LAGD runs \\
Optimizer & AdamW \\
Learning rate & $2\times10^{-4}$ \\
Learning-rate schedule & Linear \\
Maximum sequence length & 512 tokens \\
Training microbatch size & 5 \\
\addlinespace
\multicolumn{2}{l}{\textbf{LAGD scoring}} \\
Recorded layers & $[1,4,8,12,16,20,24,28,32]$ \\
Subspace rank & $r=4$ \\
Reference path & Canonical Grassmann geodesic \\
Label-correction scale & $\alpha=1$ \\
Depth representation & First $K=5$ Dirichlet modes \\
Spectral weighting & Inverse-Laplacian weighting \\
Score aggregation & Equal weights for standardized endpoint and bending scores \\
Subspace approximation & Randomized SVD, width 12, five iterations \\
Candidate-scoring batch size & 16 \\
\addlinespace
\multicolumn{2}{l}{\textbf{Evaluation and hardware}} \\
Evaluation framework & lm-evaluation-harness 0.4.11 \\
ARC-Challenge & 0-shot normalized accuracy \\
GSM8K & 8-shot chain-of-thought; flexible-extract exact match \\
IFEval & 0-shot prompt-level strict accuracy \\
Hardware & One NVIDIA A100-SXM4-80GB GPU \\
\bottomrule
\end{tabular}
\caption{Main training, selection, and evaluation settings.}
\label{tab:experiment-config}
\end{table}

All scores below are percentages.  ARC-Challenge (ARC-C) measures
scientific reasoning, GSM8K measures mathematical reasoning, and IFEval
measures instruction following.  We report the three metrics separately
rather than combining them into a single score.

\clearpage
\subsection{Results from Individual Runs}

Tables~\ref{tab:per-run-qwen} and~\ref{tab:per-run-llama} report the
complete results from three independent runs.  The labels R1--R3 are
anonymous run indices and do not encode specific seed values.  Reporting
the individual observations here complements aggregate mean and
standard-deviation results by exposing the run-to-run variation directly.

\begin{table}[H]
\centering
\small
\setlength{\tabcolsep}{8pt}
\begin{tabular}{lrrrrrrrrr}
\toprule
& \multicolumn{3}{c}{\textbf{ARC-C}}
& \multicolumn{3}{c}{\textbf{GSM8K}}
& \multicolumn{3}{c}{\textbf{IFEval}} \\
\cmidrule(lr){2-4}\cmidrule(lr){5-7}\cmidrule(lr){8-10}
\textbf{Method} & \textbf{R1} & \textbf{R2} & \textbf{R3}
& \textbf{R1} & \textbf{R2} & \textbf{R3}
& \textbf{R1} & \textbf{R2} & \textbf{R3} \\
\midrule
Full     & 61.77 & 63.14 & 62.20 & 84.69 & 80.82 & 84.38 & 29.94 & 29.57 & 32.16 \\
Random   & 61.86 & 61.95 & 62.03 & 84.69 & \textbf{86.96} & 87.11 & 36.04 & 33.27 & 35.67 \\
GREATS   & 63.14 & 63.14 & 62.54 & 85.14 & 85.90 & 87.49 & 38.82 & 41.59 & 42.33 \\
Max-Grad & \textbf{64.08} & \textbf{64.16} & \textbf{63.99} & 85.97 & 84.46 & 87.49 & 41.59 & 41.66 & 42.06 \\
UDS      & 62.37 & 62.12 & 61.95 & 86.28 & 86.64 & 87.41 & 39.56 & 39.37 & 40.67 \\
T-SHIRT  & 61.86 & 61.52 & 62.29 & 85.90 & 86.34 & 87.26 & 40.67 & 40.11 & 39.56 \\
\textbf{LAGD}
         & 63.05 & 62.69 & 63.14 & \textbf{86.96} & 86.35 & \textbf{87.57}
         & \textbf{43.44} & \textbf{42.14} & \textbf{42.70} \\
\bottomrule
\end{tabular}
\caption{Qwen3-8B benchmark scores from three independent runs.  Bold
denotes the best result in each run and benchmark.}
\label{tab:per-run-qwen}
\end{table}

\begin{table}[H]
\centering
\small
\setlength{\tabcolsep}{8pt}
\begin{tabular}{lrrrrrrrrr}
\toprule
& \multicolumn{3}{c}{\textbf{ARC-C}}
& \multicolumn{3}{c}{\textbf{GSM8K}}
& \multicolumn{3}{c}{\textbf{IFEval}} \\
\cmidrule(lr){2-4}\cmidrule(lr){5-7}\cmidrule(lr){8-10}
\textbf{Method} & \textbf{R1} & \textbf{R2} & \textbf{R3}
& \textbf{R1} & \textbf{R2} & \textbf{R3}
& \textbf{R1} & \textbf{R2} & \textbf{R3} \\
\midrule
Full     & 55.29 & 54.86 & 55.03 & 42.23 & 43.21 & 40.86 & 14.97 & 15.34 & \textbf{15.33} \\
Random   & 54.78 & 55.63 & 56.66 & 42.08 & 44.73 & 43.21 & 9.61 & 15.16 & 14.42 \\
GREATS   & 56.31 & 56.57 & 56.57 & 43.82 & 45.19 & 44.35 & 11.83 & 12.01 & 11.46 \\
Max-Grad & 56.40 & \textbf{57.59} & 57.42 & 41.70 & 40.64 & 40.41 & 9.61 & 7.76 & 8.50 \\
UDS      & 55.55 & 54.86 & 55.80 & 45.19 & 44.87 & 43.90 & 15.16 & 15.34 & 15.16 \\
T-SHIRT  & 57.00 & 55.46 & 55.20 & 43.21 & \textbf{46.10} & \textbf{44.88} & 13.12 & 14.23 & 12.01 \\
LAGD     & \textbf{57.68} & 56.66 & \textbf{57.59} & 43.75 & 43.75 & 44.58 & 13.86 & 14.79 & 13.49 \\
\textbf{LAGD-Long}
         & 56.48 & 56.23 & 55.80 & \textbf{45.64} & 44.73 & 44.81
         & \textbf{17.56} & \textbf{16.27} & 14.60 \\
\bottomrule
\end{tabular}
\caption{Llama-3.1-8B benchmark scores from three independent runs.  Bold
denotes the best result in each run and benchmark.}
\label{tab:per-run-llama}
\end{table}

\subsection{Data-Budget Sensitivity}
\label{app:budget-sensitivity}

We evaluate unconstrained LAGD at selection rates of $1\%$, $5\%$,
$10\%$, $15\%$, and $20\%$.  The $10\%$ Qwen row uses the LAGD result
reported in the main comparison so that the default operating point is
consistent across tables.

\begin{table}[H]
\centering
\small
\setlength{\tabcolsep}{7pt}
\begin{tabular}{lrrrrr}
\toprule
\textbf{Model} & \textbf{Selected budget} & \textbf{ARC-C}
& \textbf{GSM8K} & \textbf{IFEval} & \textbf{Training time (s)} \\
\midrule
Qwen3-8B & $1\%$  & 62.63 & 85.52 & 42.70 & 2646.90 \\
          & $5\%$  & 62.63 & 85.82 & 40.85 & 2687.70 \\
          & $10\%$ & \textbf{63.05} & \textbf{86.96} & \textbf{43.44} & 2863.40 \\
          & $15\%$ & 62.03 & 86.58 & 29.39 & 2973.80 \\
          & $20\%$ & 61.86 & 85.82 & 30.50 & 3098.03 \\
\midrule
Llama-3.1-8B & $1\%$  & 57.34 & 38.51 & 8.32  & 2428.10 \\
              & $5\%$  & 56.83 & 40.79 & 12.20 & 2486.40 \\
              & $10\%$ & 57.08 & 43.75 & \textbf{13.86} & 2648.60 \\
              & $15\%$ & \textbf{57.94} & 43.82 & 12.38 & 2721.30 \\
              & $20\%$ & 56.83 & \textbf{44.35} & 12.57 & 2893.63 \\
\bottomrule
\end{tabular}
\caption{Single-run data-budget sensitivity for unconstrained LAGD.  Bold
denotes the best score for each model and benchmark.}
\label{tab:budget-sensitivity}
\end{table}

For Qwen, the default $10\%$ budget gives the strongest result on all
three benchmarks in this sweep.  For Llama, ARC-C peaks at $15\%$, GSM8K
at $20\%$, and IFEval at $10\%$.  These results show that the preferred
selection rate can depend on both the model and the downstream capability.

\clearpage
\subsection{Ablation Results}
\label{app:ablation-absolute}
\small
\setlength{\intextsep}{6pt}
\setlength{\parskip}{2pt}
\captionsetup{skip=5pt}

Table~\ref{tab:ablation-absolute} reports absolute scores for the Llama
ablation study.  The reference configuration uses nine uniformly spaced,
naturally ordered layers, rank $r=4$, the Grassmann geodesic, and
inverse-Laplacian mode weighting.

\noindent\begin{minipage}[t]{0.48\textwidth}
\vspace{0pt}\captionsetup{type=table}\centering\small
\setlength{\tabcolsep}{3.5pt}
\renewcommand{\arraystretch}{0.98}
\begin{tabular}{lrrr}
\toprule
Setting & ARC-C & GSM8K & IFEval \\
\midrule
LAGD reference & 57.68 & 43.75 & 13.86 \\
\midrule
3 layers & 55.72 & 40.79 & 14.42 \\
5 layers & 56.83 & 43.52 & 12.01 \\
Early-biased 9 & 57.94 & 42.08 & 12.38 \\
Late-biased 9 & 55.55 & 43.21 & 14.97 \\
Shuffled uniform 9 & 56.57 & 42.68 & 12.01 \\
\midrule
$S_{\rm end}$ only & 56.57 & 40.94 & 13.12 \\
$S_{\rm bend}$ only & 56.57 & 44.58 & 12.94 \\
\midrule
Rank $r=2$ & 56.40 & 43.44 & 12.94 \\
Rank $r=8$ & 57.34 & 42.30 & 13.68 \\
\midrule
Procrustes linear + QR & 57.68 & 43.59 & 11.83 \\
Uniform mode weights & 56.83 & 43.90 & 12.94 \\
\bottomrule
\end{tabular}
\caption{Absolute scores for the single-run Llama ablation study.}
\label{tab:ablation-absolute}
\end{minipage}\hfill%
\begin{minipage}[t]{0.48\textwidth}
\vspace{0pt}\captionsetup{type=table}
The default configuration provides the most balanced performance across
the three benchmarks.  Individual alternatives can improve one metric---for
example, the bending-only score improves GSM8K---but generally reduce the
other two.  Shuffling the uniformly spaced layers decreases all three
metrics, supporting the use of the natural depth order.

\smallskip
We additionally vary the relative weights of the standardized endpoint and
bending components.  Equal weighting gives the strongest GSM8K score and
the most balanced result, while a larger endpoint weight slightly improves
IFEval.

\par\medskip
\centering
\small
\setlength{\tabcolsep}{6pt}
\begin{tabular}{lrrr}
\toprule
\textbf{$S_{\rm end}:S_{\rm bend}$} & \textbf{ARC-C}
& \textbf{GSM8K} & \textbf{IFEval} \\
\midrule
$1:3$ & 57.59 & 43.21 & 11.65 \\
$1:1$ (default) & \textbf{57.68} & \textbf{43.75} & 13.86 \\
$3:1$ & \textbf{57.68} & 42.91 & \textbf{14.05} \\
\bottomrule
\end{tabular}
\caption{Endpoint--bending weight ablation on Llama-3.1-8B.  Bold denotes
the best score in each column.}
\label{tab:score-weight-ratio}
\end{minipage}\par

\subsection{Performance--Efficiency Analysis}
\label{app:runtime-audit}

Table~\ref{tab:runtime-values} reports end-to-end selection and training
time under the common experimental setup.  Speedup is measured relative to
Full for the same base model.  The LAGD row uses the default unconstrained
configuration for both models; LAGD-Long is reported separately because it
is the Llama configuration used in the main performance comparison.

\noindent\begin{minipage}[t]{0.49\textwidth}\vspace{0pt}\captionsetup{type=table}
\centering
\small
\setlength{\tabcolsep}{5pt}
\begin{tabular}{lrrrr}
\toprule
& \multicolumn{2}{c}{\textbf{Qwen3-8B}}
& \multicolumn{2}{c}{\textbf{Llama-3.1-8B}} \\
\cmidrule(lr){2-3}\cmidrule(lr){4-5}
\textbf{Method} & \textbf{Hours} & \textbf{Speedup}
& \textbf{Hours} & \textbf{Speedup} \\
\midrule
Full      & 1.237 & $1.00\times$ & 1.119 & $1.00\times$ \\
Random    & 0.125 & $9.90\times$ & 0.108 & $10.36\times$ \\
Max-Grad  & 1.860 & $0.67\times$ & 1.910 & $0.59\times$ \\
GREATS    & 5.900 & $0.21\times$ & 3.534 & $0.32\times$ \\
UDS       & 0.800 & $1.55\times$ & 0.820 & $1.37\times$ \\
T-SHIRT   & 0.929 & $1.33\times$ & 0.888 & $1.26\times$ \\
\textbf{LAGD}
          & \textbf{0.794} & \textbf{$1.56\times$}
          & \textbf{0.734} & \textbf{$1.52\times$} \\
LAGD-Long & -- & -- & 0.813 & $1.38\times$ \\
\bottomrule
\end{tabular}
\caption{End-to-end selection and training time on one NVIDIA
A100-SXM4-80GB GPU.  Values are single-run point estimates.  Bold marks the
fastest model-aware configuration for each model.  T-SHIRT time is the sum
of its separately recorded offline selection and training stages.}
\label{tab:runtime-values}
\end{minipage}\hfill%
\begin{minipage}[t]{0.49\textwidth}
\vspace{0pt}
Default LAGD completes selection and training in 0.794 hours on Qwen and
0.734 hours on Llama, corresponding to speedups of $1.56\times$ and
$1.52\times$ over Full.  It is the fastest model-aware configuration on
both models.  Random is cheaper overall but does not provide a
model-adaptive selection signal.  LAGD-Long requires 0.813 hours on Llama,
which remains $1.38\times$ faster than Full.

\smallskip
Figure~\ref{fig:performance-efficiency} relates runtime to downstream
performance without averaging the three benchmarks into a single score.
The plotted task scores follow the main comparison.  The LAGD point uses
the main-comparison configuration for each model: default LAGD for Qwen and
LAGD-Long for Llama.

\smallskip
Runtime values are measurements on the reported system rather than
hardware-independent constants.  Section~\ref{app:implementation} gives
the corresponding asymptotic comparison with backward-based selectors.
\end{minipage}\par
\begin{figure}[H]
\centering
\includegraphics[width=0.49\textwidth]{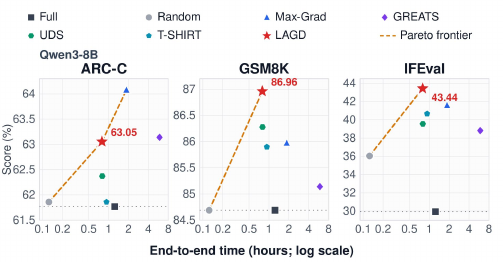}\hfill
\includegraphics[width=0.49\textwidth]{figures/performance_efficiency_pareto_en_v6_llama.pdf}
\caption{Performance--efficiency trade-offs on Qwen3-8B and
Llama-3.1-8B.  The left and right panels show Qwen and Llama,
respectively.  The LAGD time coordinates are 0.794 hours for default Qwen
LAGD and 0.813 hours for Llama LAGD-Long.  Higher and further left is
better.  Dashed curves show empirical Pareto frontiers, and dotted
horizontal lines mark Full.}
\label{fig:performance-efficiency}
\end{figure}

\par\endgroup
\twocolumn
\flushbottom
\section{Interpretation and Limitations}
\label{app:limitations}

\subsection{Two Complementary Diagnostic Axes}

Before calibration, the two nonnegative energies give four diagnostic
cases.  ``High'' and ``low'' are relative to the current candidate
group, not universal thresholds:

\begin{itemize}
\item \textbf{Low endpoint, low bending:} the final subspace is near the
local label target and the trajectory has little coherent detour.
\item \textbf{High endpoint, low bending:} a terminal label-relative gap
remains, but its minimum-variation bridge explains most residual
structure.
\item \textbf{Low endpoint, high bending:} the endpoint reaches the
target neighborhood after a coherent interior detour, consistent with
late compensation.
\item \textbf{High endpoint, high bending:} unresolved terminal mismatch
and persistent interior deviation are both present.
\end{itemize}

This plane captures the central difference from endpoint-only
selection.  Two candidates can reach similar final subspaces while only
one takes a coherent detour; conversely, a smooth residual path can
still end far from the label target.  Neither component determines the
other, which is also reflected by the component ablations.

\subsection{Representation and Geometric Boundaries}

LAGD observes teacher-forced states.  This makes scores deterministic
conditional on the model and ensures that every gold position is
represented, but it does not measure a free-running generation path.
Exposure errors, alternative continuations, and decoding effects are
outside the score.

The target is a one-step, model-relative endpoint, not an oracle hidden
state or the representation after fully training on an example.
Proposition 3 justifies its local label direction; it does not equate
subspace distance with future validation-loss reduction.  The target
also depends on the current output head, so raw energies from different
architectures are not directly comparable.

Low-rank subspaces suppress weak directions but discard information.
Near a repeated singular value at the truncation boundary, a small
perturbation can rotate the estimated subspace.  Short responses provide
fewer rows for estimation; the five-token filter and $r=4$ guarantee
basic feasibility but do not equalize estimation variance across
lengths.

The sine modes describe frequency on the recorded layer grid.  Behavior
between sampled layers is unobserved, and changing to a nonuniform grid
requires a matching nonuniform Laplacian.  Near a Grassmann cut locus,
the shortest logarithm can be nonunique or ill conditioned; the event
rate and fixed handling policy are therefore part of reproducibility.

\subsection{Selection Boundaries}

Scores are candidate-set relative and become nonstationary as online
training changes the model.  They are suitable for allocating a
per-round budget, not as globally calibrated probabilities or
transferable thresholds.  For auditing, implementations should retain
raw energies, log energies, calibration statistics, and final scores.

LAGD has no explicit diversity or label-quality term.  Near-duplicates
can all rank highly, and a noisy or adversarial gold response can create
a large discrepancy that is difficult rather than useful.  A quality
filter or diversity-aware optimizer may be valuable for other pools,
but either addition changes the evaluated selector and must be reported.

``Forward-only'' means that candidate scoring avoids backpropagation
through Transformer parameters.  The method still retains selected
hidden states, computes low-rank factorizations, and multiplies
probability residuals by $\mathbf W_{\rm out}$.  Terminal loss is cheaper
in principle; the empirical claim is a favorable end-to-end trade-off
against the tested selectors, not zero selection overhead.

\subsection{Scope of Evidence}

The experiments cover two 8B-scale model families, cleaned Alpaca
instruction tuning, and ARC-C, GSM8K, and IFEval.  They do not establish
the same ordering for other scales, modalities, languages, pretraining
selection, preference optimization, or long-context data.  The main
table also uses unconstrained LAGD for Qwen and LAGD-Long for Llama, so
it compares explicit reported variants rather than one identical length
allocation policy across both families.

The data-budget sweep, response-length controls, component ablations,
and endpoint--bending weight ratios are single-seed analyses.  They
identify sensitivity patterns and controlled point differences, but do
not quantify cross-seed uncertainty.  The nonmonotonic budget curves in
particular should not be read as a general claim that less data is
always preferable.

Within this scope, the evidence has a coherent chain: multi-seed results
test downstream performance, runtimes test the efficiency axis, matched
length profiles isolate a major allocation confounder, and ablations
connect performance to layer order, score components, rank, geodesic
reference, inverse-Laplacian weighting, and endpoint--bending balance.
The budget sweep adds an operating-point sensitivity check.  The
geometric results in this appendix justify the construction; empirical
utility remains the claim tested by that chain rather than a universal
theorem.

\end{document}